\PassOptionsToPackage{table}{xcolor}
\PassOptionsToPackage{T2A}{fontenc}
\PassOptionsToPackage{breaklinks}{hyperref}
\documentclass[10pt,onecolumn,logo]{nv}

\usepackage{cite}
\usepackage{cleveref}
\def\AIRCVPR{} 
\def\SAILARXIV{} 
\usepackage{booktabs} 
\usepackage{caption}  
\usepackage{pifont}

\usepackage{amssymb}
\usepackage{subcaption}
\usepackage[table]{xcolor}
\usepackage{xcolor}   
\usepackage{multirow}
\usepackage{makecell} 
\usepackage{url}
\usepackage{booktabs}
\usepackage{graphicx}
\usepackage{tabularx}
\usepackage{wrapfig}
\usepackage{placeins}
\usepackage{needspace}
\usepackage{animate}
\usepackage{xspace}
\usepackage{amsmath,amsfonts,bm}
\usepackage{enumitem}
\ifdefined\AIRCVPR\else
  \usepackage{cite}
\fi
\usepackage[ruled]{algorithm2e}
\usepackage{tikz}
\usetikzlibrary{arrows.meta,calc,fit,positioning}

\newcommand{\paperrefnames}{%
  \crefname{section}{Sec.}{Secs.}%
  \crefname{table}{Tab.}{Tabs.}%
  \crefname{figure}{Fig.}{Figs.}%
  \crefname{algorithm}{Alg.}{Algs.}%
}
\ifdefined\AIRCVPR
  \AtEndPreamble{\paperrefnames}
\else
  \usepackage{cleveref}
  \paperrefnames
\fi

\definecolor{cvprblue}{rgb}{0.21,0.49,0.74}
\definecolor{iccvblue}{rgb}{0.21,0.49,0.74}
\definecolor{mitblue}{rgb}{0.88,0.95,0.96}
\definecolor{gold}{rgb}{0.75,0.6,0.12}
\colorlet{shadecolor}{gray!40}
\definecolor{mydarkred}{rgb}{0.8,0.02,0.02}
\providecolor{nvidiagreen}{HTML}{76B900}

\newcommand{\todo}[1]{\textbf{\color{red}[TODO: #1]}}

\newcolumntype{g}{>{\columncolor{mitblue}}c}
\newcolumntype{f}{>{\columncolor{mitblue}}l}
\newcolumntype{h}{>{\columncolor{mitblue}}r}
\newcolumntype{i}{>{\columncolor{gray}}c}

\def\modelname{SAIL-RL\xspace}

\usepackage[most]{tcolorbox}

\ifdefined\SAILARXIV
  \newenvironment{papercolumnfigure}[2][]{%
    \wrapfigure{#2}{0.48\textwidth}\centering
  }{\endwrapfigure}
  \newcommand{\paperwrapspace}[1]{\Needspace{#1\baselineskip}}
  \newcommand{\paperwrapclear}{%
    \par
    \ifnum\value{WF@wrappedlines}>1\relax
      \vspace{\dimexpr\baselineskip*\value{WF@wrappedlines}\relax}%
    \fi
    \WFclear
  }
  \newcommand{\paperablationwidth}{\textwidth}
\else
\ifdefined\AIRCVPR
  \newenvironment{papercolumnfigure}[2][]{\figure[!t]\centering}{\endfigure}
  \newenvironment{papercolumntable}{\table[!t]\centering}{\endtable}
  \newcommand{\paperwrapspace}[1]{}
  \newcommand{\paperwrapclear}{}
\else
  \newenvironment{papercolumnfigure}[2][]{%
    \wrapfigure[#1]{#2}{0.48\textwidth}\centering
  }{\endwrapfigure}
  
  \newcommand{\paperwrapspace}[1]{\Needspace{#1\baselineskip}}
  \newcommand{\paperwrapclear}{\par\medskip\WFclear}
\fi
  \newcommand{\paperablationwidth}{0.75\textwidth}
\fi

\pdfmapfile{+cm-super-t2a.map}
\input{glyphtounicode}
\title{SAIL-RL: Supervising Diffusion Reinforcement Learning
  \mbox{with Agents in the Loop}}

\hypersetup{
  urlcolor=nvidiagreen,
  pdftitle={SAIL-RL: Supervising Diffusion Reinforcement Learning with Agents in the Loop},
  pdfauthor={Junyi Wu, Yuchao Gu, Junyu Chen, Wenhang Ge, Song Han, Han Cai}
}
\author{Junyi Wu, Yuchao Gu,
  Junyu Chen, Wenhang Ge, Song Han, Han Cai\textsuperscript{*}}
\affil{NVIDIA\\
  \href{https://nvlabs.github.io/AnyFlow/sail-rl/}{%
    \textcolor[HTML]{EC008C}{\texttt{https://nvlabs.github.io/AnyFlow/sail-rl/}}}}
\correspondingauthor{Han Cai (\href{mailto:hcai@nvidia.com}{hcai@nvidia.com})}
\fancypagestyle{arxivfirst}[firststyle]{%
  \fancyfoot[L]{%
    \footerfont
    \textsuperscript{*} Corresponding author: \the\correspondingauthor
  }%
}
\begin{abstract} Diffusion reinforcement learning (RL) improves image generation during post-training by using reward feedback to correct generation errors and enhance visual quality. Prior work has largely focused on reward models and optimization algorithms, while often relying on fixed, handcrafted training prompts and scoring criteria. Static supervision falls behind when training tasks no longer expose the model's errors or rubrics fail to distinguish them. \ifdefined\SAILARXIV
To bridge this gap, we introduce \textbf{\modelname{}}, a training-time harness for diffusion RL that uses rollout feedback to adapt training prompts and rubrics to the model’s evolving weaknesses.
\else
To bridge this gap, we introduce \textbf{\modelname{}}, built on the insight that agents in the training loop can dynamically adapt the input distribution and evaluation criteria to target the model’s evolving weaknesses.
\fi To achieve this, \modelname{} co-evolves Prompt Skills and Rubric Skills, reusable strategies for task construction and evaluation. The agent reviews groups of generated images alongside their question-level scores to decide which requirements future prompts should emphasize and which errors their rubrics should penalize. 
Experiments on FLUX.2 and Z-Image show that \modelname{} consistently outperforms RL with fixed, handcrafted prompts and rubrics throughout training. With the same RL optimization algorithm, \modelname{} achieves higher final scores on FLUX.2 than fixed supervision on both CVTG word accuracy (59.53 vs.\ 41.73) and GenEval2 GM (39.92 vs.\ 36.10), highlighting the potential of incorporating agents into the RL post-training loop.

 \end{abstract}

\begin{document}
\maketitle
\thispagestyle{arxivfirst}
\ifdefined\SAILARXIV
  \par\addvspace{\intextsep}
  \noindent\begin{minipage}{\linewidth}
    \centering
    \captionsetup{type=figure}
    \includegraphics[width=\linewidth]{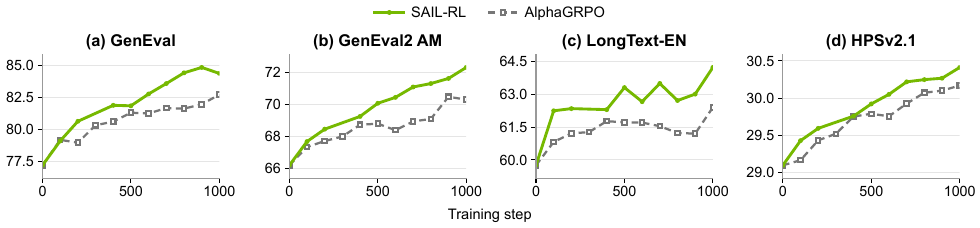}
\else
  \begin{papercolumnfigure}{r}
    \centering
    \includegraphics[width=\linewidth]{figures/training_trends.pdf}
\fi
  \ifdefined\AIRCVPR
    \caption{\modelname{} consistently outperforms AlphaGRPO throughout RL post-training on FLUX.2.}
  \else
    \caption{\modelname{} shows \todo{consistently outperforms AlphaGRPO throughout RL post-training on FLUX.2.}}
  \fi
  \label{fig:training_trends}
\ifdefined\SAILARXIV
  \end{minipage}\par\addvspace{\intextsep}
\else
  \end{papercolumnfigure}
\fi

\section{Introduction}
\label{sec:intro}

Diffusion reinforcement learning (RL) improves image generation during
post-training by rewarding outputs that better follow user requests and
exhibit higher visual quality~\cite{black2023ddpo,liu2025flowgrpo,zheng2025diffusionnft}.
Progress has largely centered on learning better reward
models~\cite{xu2023imagereward,wu2023hpsv2,kirstain2023pickapic} and
developing algorithms that turn reward feedback into effective policy
updates. Rubric-based RL makes this feedback more explicit: a multimodal
verifier answers questions about requested content and rendering quality,
and its confidence scores form the
reward~\cite{feng2025rubricrl,huang2026alphagrpo}. \ifdefined\AIRCVPR
These advances improve training stability and generation quality in diffusion RL.
\else
These advances improve
how outputs are evaluated and optimized, but the training prompts and
scoring criteria are often handcrafted before training and remain fixed
as the generator learns.
\fi

\ifdefined\SAILARXIV\else
  \ifdefined\SAILARXIV
  \par\addvspace{\intextsep}
  \noindent\begin{minipage}{\linewidth}
    \centering
    \captionsetup{type=figure}
    \includegraphics[width=\linewidth]{figures/training_trends_arxiv.pdf}
\else
  \begin{papercolumnfigure}{r}
    \centering
    \includegraphics[width=\linewidth]{figures/training_trends.pdf}
\fi
  \ifdefined\AIRCVPR
    \caption{\modelname{} consistently outperforms AlphaGRPO throughout RL post-training on FLUX.2.}
  \else
    \caption{\modelname{} shows \todo{consistently outperforms AlphaGRPO throughout RL post-training on FLUX.2.}}
  \fi
  \label{fig:training_trends}
\ifdefined\SAILARXIV
  \end{minipage}\par\addvspace{\intextsep}
\else
  \end{papercolumnfigure}
\fi

\fi

\ifdefined\AIRCVPR
However, although RL algorithms continue to improve, training prompts and
scoring criteria are often handcrafted in advance and remain fixed. A fixed prompt distribution may become misaligned with the model's current
capabilities, reducing the informativeness of training feedback. Meanwhile,
fixed rubrics may overlook the distinctions between better and worse outputs. Improving reward models or RL
algorithms alone does not address this mismatch, motivating prompts and rubrics
that adapt throughout training.
\else
Static supervision loses value when it no longer exposes or
distinguishes the model's remaining errors.
A fixed prompt distribution continues to allocate practice to familiar
requirements even when the model's remaining errors concern their
interactions or more demanding contexts. Tasks that were useful early
in training can become uniformly successful, while other prompts may
remain too difficult to produce useful comparisons. A fixed rubric can
also overlook the differences that now separate better and worse
outputs. Better reward models and optimizers alone do not determine
which tasks should be practiced next or which task-specific distinctions
should receive reward. The question is how to keep training supervision
informative for a changing learner.
\fi

\ifdefined\AIRCVPR
\ifdefined\SAILARXIV
To tackle this problem, we introduce \textbf{\modelname{}}, a training-time
harness for supervising diffusion RL with agents in the loop.
\else
To tackle this problem, we introduce \textbf{\modelname{}}, which aims to
\underline{\textbf{\textit{S}}}upervise RL training with
\underline{\textbf{\textit{A}}}gents \underline{\textbf{\textit{I}}}n the
\underline{\textbf{\textit{L}}}oop.
\fi
The key idea is to use an agent to adapt training prompts and rubrics to the
generator's evolving weaknesses through rollout feedback. Specifically, the
agent reviews generated images and question-level scores to co-evolve
\textbf{\textit{Prompt Skills}} and \textbf{\textit{Rubric Skills}}. Prompt Skills guide task
selection and prompt construction, while Rubric Skills translate task
requirements into semantic and quality checks. These skills encode reusable
authoring strategies~\cite{zhang2025ace,yang2026skillopt}, enabling supervision
to evolve throughout training without repeated manual review and authoring.
\else
We introduce \textbf{\modelname{}}, a training-time agentic framework.
Its central insight is that \textbf{an agent can turn dense rollout
feedback into continuous updates to training prompts and rubrics}.
It uses generated images and question-level scores as the generator
learns, a process that would otherwise require repeated manual review
and authoring. We represent these two functions as co-evolving
\textbf{Prompt Skills} and \textbf{Rubric Skills}.
Prompt Skills guide which requirements to practice and how to express
them across scenes; Rubric Skills guide how those requirements become
semantic and quality checks. Each skill stores a reusable authoring
strategy rather than one generated example, following the use of external
textual guidance in self-improving
agents~\cite{zhang2025ace,yang2026skillopt}.
\fi

\ifdefined\AIRCVPR
Although agents automate supervision updates, we argue that
\textbf{\textit{co-evolution of prompts and rubrics is critical to maintaining informative
training feedback}}. For example, a generic legibility check assigns similar
scores to departure boards with correct and incorrect times, whereas checking
the requested departure time distinguishes them
(Figure~\ref{fig:supervision_example}). As Prompt Skills introduce additional
row-binding and scene constraints (Figure~\ref{fig:prompt_skill_evolution}),
Rubric Skills must construct corresponding checks so that errors on these new
requirements are reflected in the reward. This co-evolution connects the errors
exposed by training tasks with those recognized by the reward.
\else
An informative training signal requires both an error to be exposed
and the reward to distinguish it. New prompts expose new errors,
but a rubric that overlooks them gives better and worse realizations
similar rewards.
Figure~\ref{fig:supervision_example} shows a simple instance: a generic
legibility question scores both departure boards highly, whereas
checking the requested time distinguishes a correct rendering from a
visually similar error. Conversely, even a precise question offers
no contrast when a task already produces uniformly correct outputs.
A Prompt Skill retains the original text target while adding
row binding and scene constraints (Figure~\ref{fig:prompt_skill_evolution}).
Prompt and Rubric Skills therefore evolve around shared visual
requirements: task revisions create distinctions for evaluation, while
scoring omissions reveal which requirements need clearer practice and
verification. Co-evolution connects what the model practices with what
the reward can recognize.
\fi

\ifdefined\SAILARXIV
  \begin{figure}[!ht]
    \centering
    \begin{minipage}[t]{0.48\linewidth}
      \vspace{0pt}
      \ifdefined\SAILARXIV\else
  \begin{papercolumnfigure}{r}
\fi
  \centering
  \small
  \begin{minipage}[t]{0.485\linewidth}
    \centering
    \includegraphics[width=\linewidth]{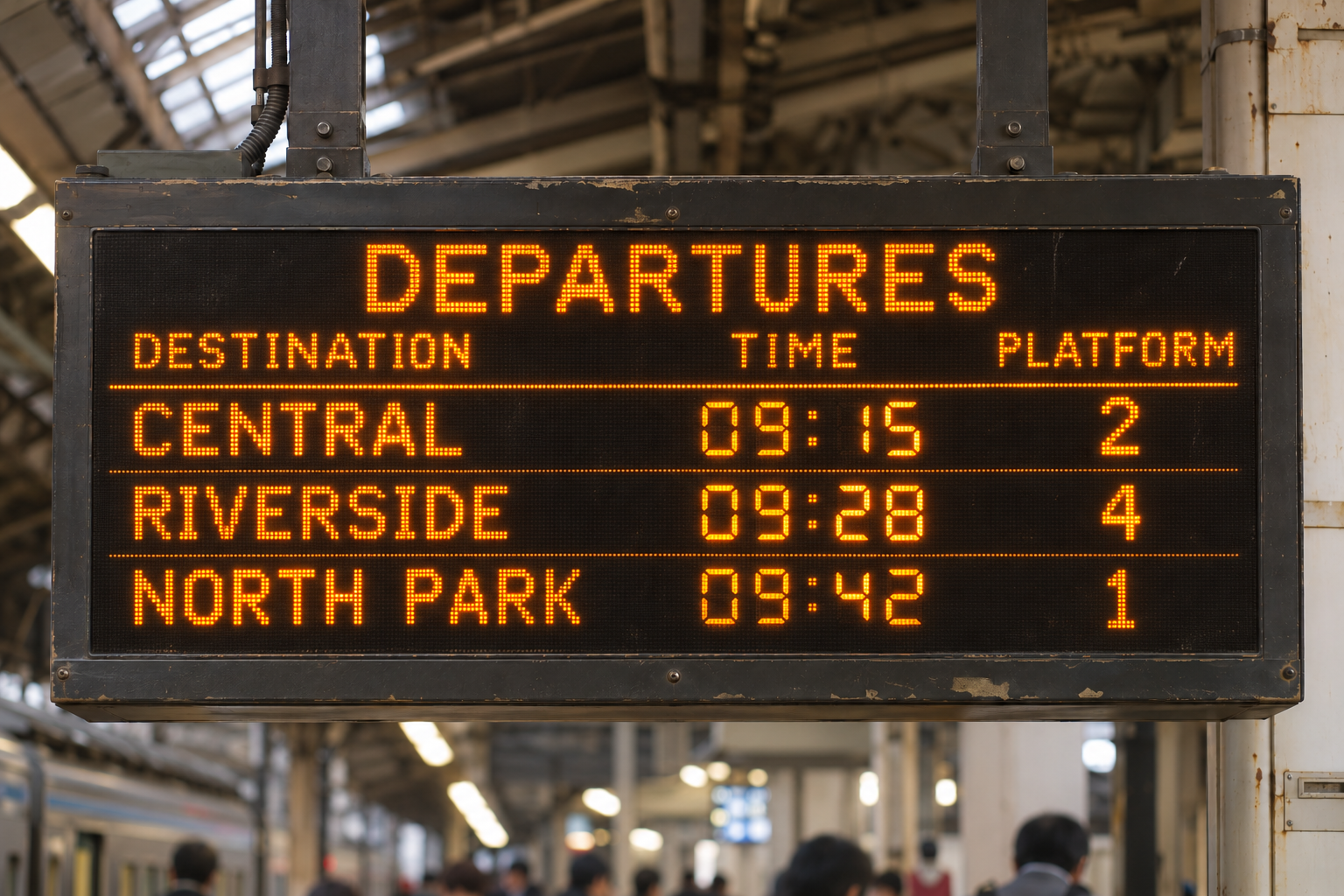}\par
    \footnotesize Left: \texttt{09:15}
  \end{minipage}\hfill
  \begin{minipage}[t]{0.485\linewidth}
    \centering
    \includegraphics[width=\linewidth]{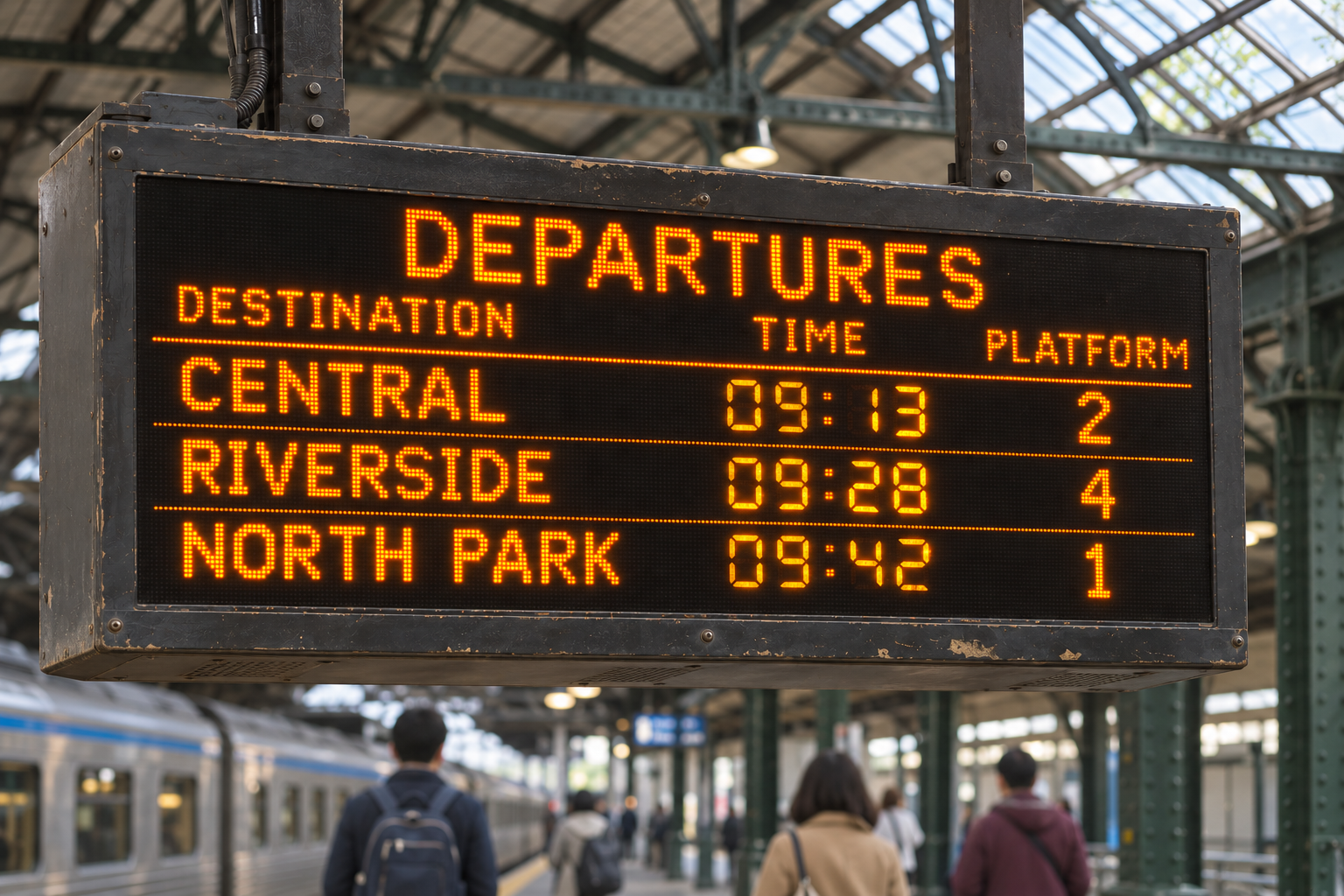}\par
    \footnotesize Right: \texttt{09:13}
  \end{minipage}
  \par\smallskip
  \begingroup
  \footnotesize
  \setlength{\tabcolsep}{3pt}
  \renewcommand{\arraystretch}{1.2}
  \begin{tabularx}{\linewidth}{@{}>{\raggedright\arraybackslash}X c c
    >{\centering\arraybackslash}p{0.15\linewidth}@{}}
    \textbf{Rubric question} & \textbf{Left} & \textbf{Right} & $|\Delta a|$ \\
    \midrule
    \rowcolor{black!4}
    \textcolor{black!55}{Is the text legible?} &
    \textcolor{black!55}{0.96} & \textcolor{black!55}{0.95} &
    \textcolor{black!55}{0.01} \\
    \rowcolor{nvidiagreen!7}
    \textbf{Does CENTRAL depart at \texttt{09:15}?} &
    \textcolor{nvidiagreen}{\textbf{0.94}} &
    \textcolor{mydarkred}{\textbf{0.18}} &
    \textbf{0.76} \\
  \end{tabularx}
  \endgroup
  \caption{A targeted rubric distinguishes correct text from a visually
  similar error. Scores are normalized Yes probabilities.}
  \label{fig:supervision_example}
\ifdefined\SAILARXIV\else
  \end{papercolumnfigure}
\fi

    \end{minipage}\hfill
    \begin{minipage}[t]{0.48\linewidth}
      \vspace{0pt}
      \input{figures/prompt_skill_evolution}
    \end{minipage}
  \end{figure}
\else
  \ifdefined\SAILARXIV\else
  \begin{papercolumnfigure}{r}
\fi
  \centering
  \small
  \begin{minipage}[t]{0.485\linewidth}
    \centering
    \includegraphics[width=\linewidth]{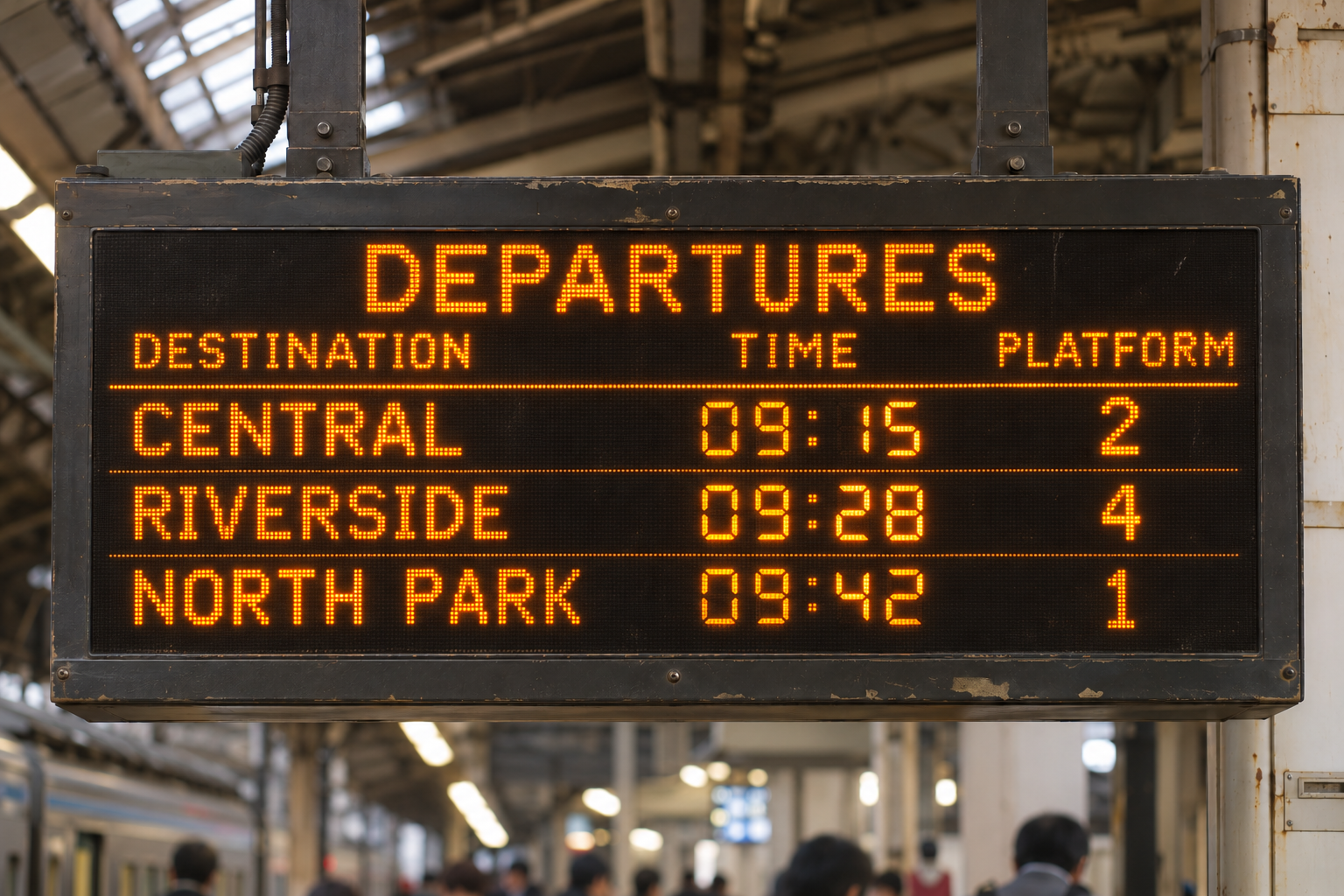}\par
    \footnotesize Left: \texttt{09:15}
  \end{minipage}\hfill
  \begin{minipage}[t]{0.485\linewidth}
    \centering
    \includegraphics[width=\linewidth]{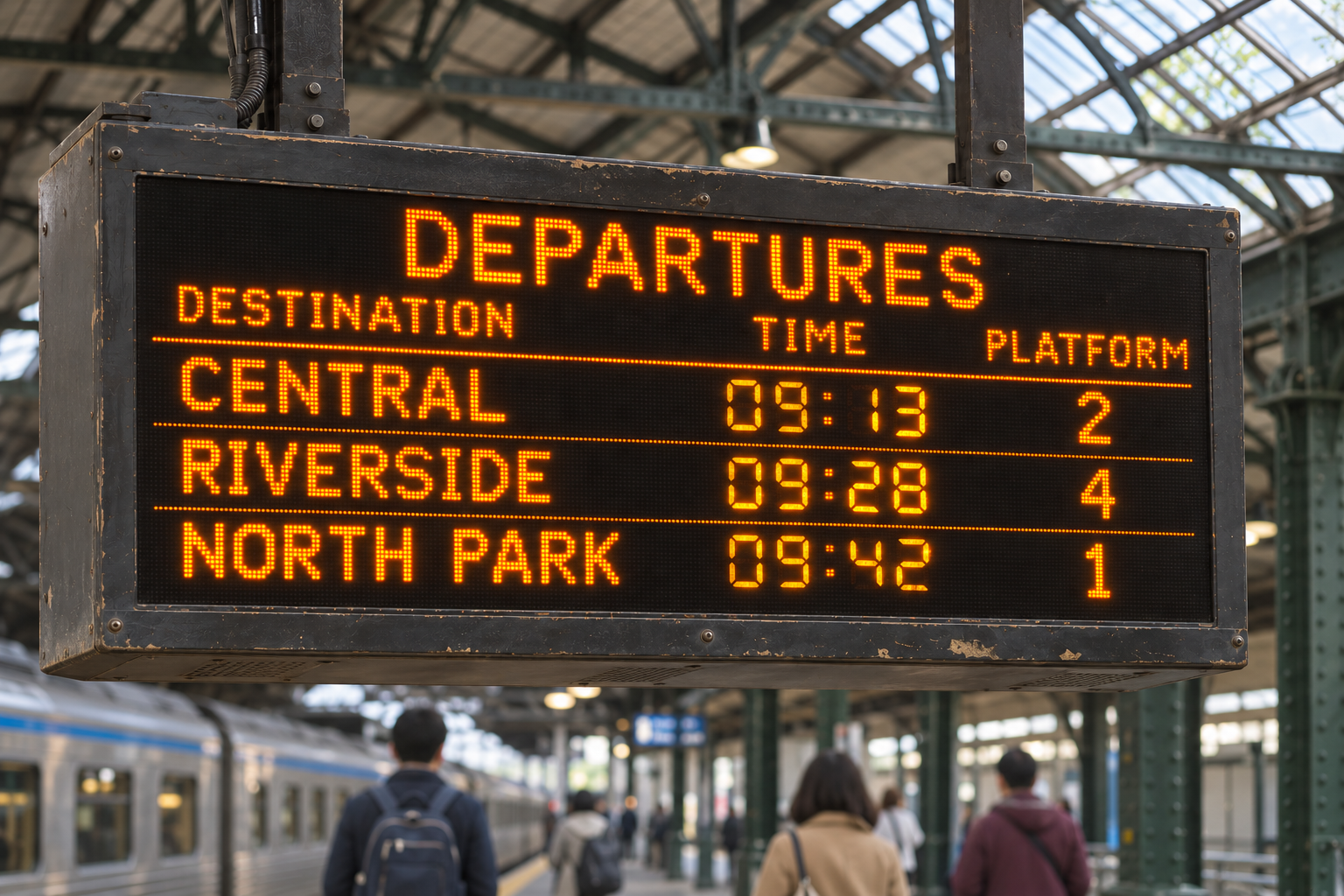}\par
    \footnotesize Right: \texttt{09:13}
  \end{minipage}
  \par\smallskip
  \begingroup
  \footnotesize
  \setlength{\tabcolsep}{3pt}
  \renewcommand{\arraystretch}{1.2}
  \begin{tabularx}{\linewidth}{@{}>{\raggedright\arraybackslash}X c c
    >{\centering\arraybackslash}p{0.15\linewidth}@{}}
    \textbf{Rubric question} & \textbf{Left} & \textbf{Right} & $|\Delta a|$ \\
    \midrule
    \rowcolor{black!4}
    \textcolor{black!55}{Is the text legible?} &
    \textcolor{black!55}{0.96} & \textcolor{black!55}{0.95} &
    \textcolor{black!55}{0.01} \\
    \rowcolor{nvidiagreen!7}
    \textbf{Does CENTRAL depart at \texttt{09:15}?} &
    \textcolor{nvidiagreen}{\textbf{0.94}} &
    \textcolor{mydarkred}{\textbf{0.18}} &
    \textbf{0.76} \\
  \end{tabularx}
  \endgroup
  \caption{A targeted rubric distinguishes correct text from a visually
  similar error. Scores are normalized Yes probabilities.}
  \label{fig:supervision_example}
\ifdefined\SAILARXIV\else
  \end{papercolumnfigure}
\fi

  \ifdefined\SAILARXIV\else
  \begin{figure}[!t]
\fi
  \centering
  \includegraphics[width=\linewidth,trim=0 28bp 0 92bp,clip]{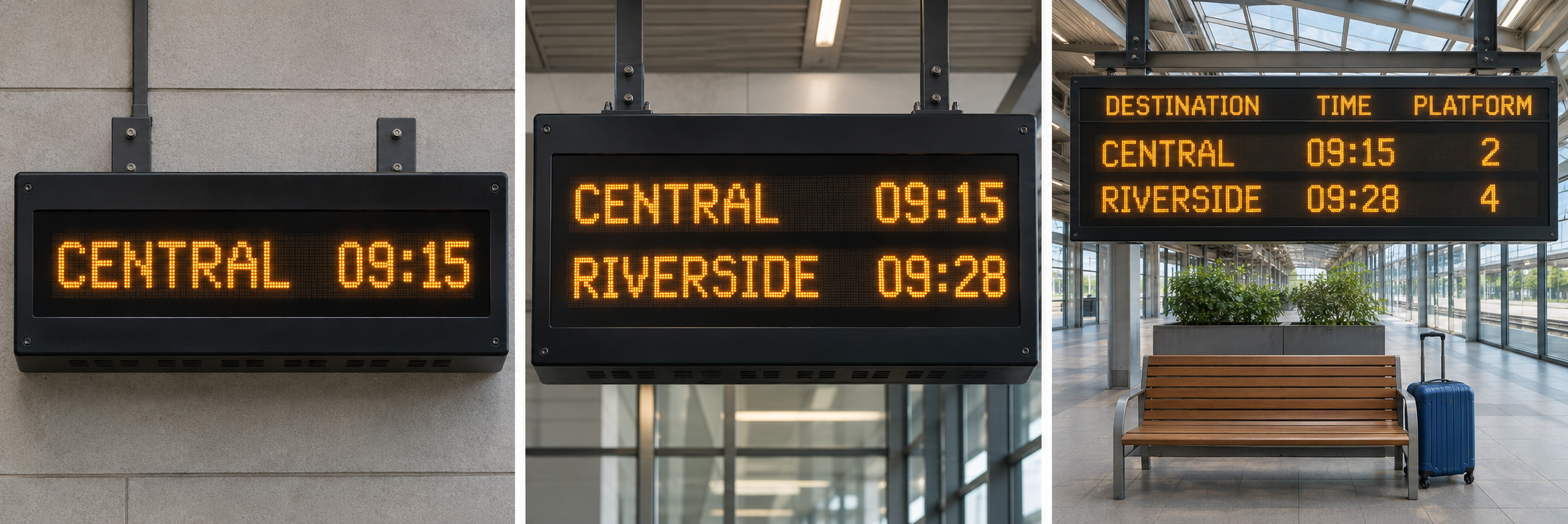}\par
  \smallskip
  {\footnotesize
    \makebox[.333\linewidth]{One line}%
    \makebox[.333\linewidth]{Bind times}%
    \makebox[.333\linewidth]{Platforms + scene}\par}
  \caption{\textbf{Prompt progression.} Generated targets illustrate how prompts can add constraints while keeping earlier ones.}
  \label{fig:prompt_skill_evolution}
\ifdefined\SAILARXIV\else
  \end{figure}
\fi

\fi

\ifdefined\AIRCVPR
To implement this co-evolution, \modelname{} alternates between
\textbf{Rollout Reflection} and \textbf{Skill-Guided Authoring} throughout RL
training. During Rollout Reflection, the agent jointly examines generated
images and question-level scores to identify the generator's remaining
weaknesses and gaps in the evaluation criteria, then revises the relevant
skills. During Skill-Guided Authoring, Prompt Skills guide the construction
of targeted training tasks, while Rubric Skills generate corresponding
evaluation questions. The resulting prompt--rubric pairs enter subsequent
RL updates, whose rollouts provide feedback for the next round of skill
evolution. This closes the supervision loop without modifying the underlying
RL algorithm. On FLUX.2 and Z-Image, \modelname{} outperforms the AlphaGRPO
baseline trained with fixed, handcrafted prompts and
rubrics~\cite{huang2026alphagrpo}, with consistent gains throughout FLUX.2
training (Figure~\ref{fig:training_trends}).
\else
\textbf{Rollout Reflection} examines images generated from the same
prompt and evaluated with the same rubric. Within a group, the
requested task is fixed, so the agent can attribute visible differences
to how the generator handled that request. The question-level scores
then show whether those differences affected the reward. When a
requirement is repeatedly missed and the relevant question already
penalizes those misses, the agent can prepare more practice through
the Prompt Skill. When clearly different outputs receive similar
scores on the available checks, the agent examines the rubric for a
criterion that is missing or too broad.

Scores alone are ambiguous: a group can receive nearly identical
rewards because its images are equally successful, because they all
make the same mistake, or because the rubric misses a difference.
These cases call for different revisions. Looking at the images
before interpreting the scores helps the agent decide whether to
change the difficulty of the task or the criteria used to score it.

The agent writes each revision as guidance for a task family. This
preserves the requirement that matters across different scenes and
lets other details vary. A review also shows when a requirement is
consistently met and offers little variation within a group. In that
case, the Prompt Skill can retain the requirement and combine it with
another one that the generator still finds difficult. The next tasks
can follow the generator's progress as its errors change.

\textbf{Skill-Guided Authoring} applies the two skills in sequence.
The Prompt Skill determines which requirement the next task should
exercise and how to express it in a scene. Once the prompt is written,
the Rubric Skill turns its requirements into checks for evidence in
the resulting image. Writing the rubric second gives the agent the
specific entities, attributes, and relations each check should refer
to. It also gives the rubric a clear scope. The reward can distinguish
how well images satisfy the requested constraints while allowing
visual details that the prompt leaves open to vary across outputs.

The two skills are coupled through the requirements expressed in the
prompt. A revision to one skill can leave the other useful on the next
task, so the agent applies both at authoring time and updates each as
the evidence warrants. Newly authored pairs then enter the same RL
update. As the policy changes, the next rollouts give the agent
evidence about both the difficulty of the task and the ability of its
questions to distinguish successful outputs. This feedback makes skill
revision an ongoing part of training.
\fi

\ifdefined\AIRCVPR\else
On FLUX.2 and Z-Image, \modelname{} outperforms the AlphaGRPO baseline
trained with fixed, handcrafted prompts and rubrics~\cite{huang2026alphagrpo}.
\fi

\ifdefined\AIRCVPR
Our contributions are summarized as follows:
\begin{itemize}[leftmargin=*]
  \item We propose \textbf{\modelname{}}, an agent-in-the-loop framework that
  adapts training supervision throughout diffusion RL without modifying the
  underlying RL algorithm.
  \item We introduce co-evolving \textbf{\textit{Prompt Skills}} and
  \textbf{\textit{Rubric Skills}}, using Rollout Reflection and Skill-Guided
  Authoring to couple targeted task construction with discriminative evaluation.
  \item We demonstrate consistent improvements over fixed, handcrafted
  supervision across FLUX.2 and Z-Image and two RL algorithms, with sustained
  gains throughout FLUX.2 training.
\end{itemize}
\else
Our contributions are:
\begin{itemize}[leftmargin=*]
  \item We formulate adaptive diffusion RL supervision through
  co-evolving Prompt Skills and Rubric Skills that connect targeted
  practice with discriminative evaluation.
  \item We develop an agent-directed reflection and authoring loop
  that turns rollout evidence into reusable supervision strategies
  without changing the underlying RL update.
  \item We outperform handcrafted supervision across two image generators
  and two RL algorithms, with sustained gains during FLUX.2
  training with Flow-GRPO.
\end{itemize}
\fi

\section{Related Work}
\label{sec:related}

\paragraph{Diffusion RL and preference alignment.}
DDPO and DPOK formulate denoising as a sequential decision process for
policy-gradient optimization~\cite{black2023ddpo,fan2023dpok}.
AlignProp and DRaFT backpropagate differentiable rewards through the
sampler, and Diffusion-DPO learns from paired
preferences~\cite{prabhudesai2023alignprop,clark2024draft,wallace2024diffusiondpo}.
Flow-GRPO and DanceGRPO adapt group-relative policy optimization to
visual generation~\cite{liu2025flowgrpo,xue2025dancegrpo}.
DiffusionNFT uses the forward process for online RL, while Advantage
Weighted Matching (AWM) weights the pretraining matching objective
by estimated advantages~\cite{zheng2025diffusionnft,xue2026awm}.
A path-space formulation relates these choices of objective and
trajectory representation~\cite{pathspace2026}. \modelname{} changes
the tasks and scoring criteria that supply supervision to the optimizer.
The experiments use Flow-GRPO and DiffusionNFT to study this change
under two update rules.

\paragraph{Adaptive training tasks.}
Curriculum learning changes which examples a learner encounters over
time~\cite{bengio2009curriculum}. In image generation, CompGen builds
a compositional curriculum, weakness-targeted post-training builds
data around diagnosed failures, and CGPO uses reward variation to
guide sampling~\cite{wang2026compgen,chen2026weaknesstargeted,li2026cgpo}.
PromptRL learns a prompt rewriter alongside the generator;
research on text conditioning examines how structured prompt
information affects visual learning~\cite{wang2026promptrl,chen2026contextscaling}.
Getting Space Right combines a tool-using spatial critic with a
mastery-guided curriculum over a capability graph~\cite{spatialcritic2026}.
APT evaluates the generator on a fixed diagnostic set and uses the
capability report to author new prompt--rubric pairs~\cite{zhang2026apt}.
\modelname{} reviews training groups themselves, using the generated
images and question-level scores to see which errors recur and
whether the current questions distinguish them. Reviewing multiple
samples for the same prompt is important here. A recurring failure can
motivate more training tasks that elicit it, while a question that
assigns similar scores to visibly different outcomes can motivate a
change to how that requirement is scored.

\paragraph{Fine-grained feedback and rubric rewards.}
ImageReward, HPS v2, and PickScore learn preference predictors from
human comparisons~\cite{xu2023imagereward,wu2023hpsv2,kirstain2023pickapic}.
GenEval, TIFA, DSG, and VQAScore assess image--text alignment at a
finer granularity~\cite{ghosh2023geneval,hu2023tifa,cho2023dsg,lin2024vqascore}.
TIFA decomposes a prompt into questions, for example, while DSG
tracks dependencies among questions. When these checks supply an
RL reward, the choice of questions determines which differences
between images become visible to the optimizer.
Rubrics as Rewards and OpenRubrics use explicit criteria in
language-model post-training~\cite{gunjal2025rar,liu2025openrubrics}.
For images, RubricRL and AlphaGRPO derive criteria from the
prompt~\cite{feng2025rubricrl,huang2026alphagrpo}. Other work derives
rubrics from preferences, generates input-specific criteria at
scoring time, or composes rubric and preference
rewards~\cite{kao2026autorubric,autorubrictoreward2026,kan2026rubricrm,quantcache,thinkingreward2026,ban2026composing}.
For example, AutoRubric-T2I selects criteria that discriminate
between preferred and rejected images, while RubricRM generates
criteria and weights for each input.
EvoRubrics optimizes the rubric generator jointly with the policy,
and ARISE-RL trains a task-and-rubric generator alongside a
reasoning solver~\cite{ding2026evorubrics,zhang2026arise}. In
\modelname{}, the author updates reusable guidance for writing
tasks and questions. The verifier and reward aggregation stay fixed
as the questions change which visual errors affect policy updates.

\paragraph{Skill evolution from rollout feedback.}
Voyager and Reflexion retain experience in executable skills and
reflective memory~\cite{wang2023voyager,shinn2023reflexion}.
ProTeGi, TextGrad, and GEPA use textual feedback to optimize prompts,
while ACE revises contextual playbooks~\cite{pryzant2023protegi,yuksekgonul2024textgrad,agrawal2025gepa,zhang2025ace}.
EvoSkill, SkillOpt, and SkillRevise test proposed skill revisions,
and WikiSkill consolidates evidence across revisions in a persistent
knowledge base~\cite{evoskill2026,yang2026skillopt,skillrevise2026,wikiskill2026}.
SEED distills the effects of hindsight skills into the policy, while
ARISE pairs rubric rewards with skills that guide exploration in the
policy context~\cite{wu2026seed,feng2026arise}. In \modelname{}, the
author's skills govern the prompts and questions used to train the
diffusion policy. A revision can carry across scenes with the same
visual requirement and be reconsidered when later rollouts show how
the generator has changed. Persistent memory lets the author retain
lessons supported by repeated observations when it clears its active
revisions.

\section{Preliminaries}
\label{sec:preliminary}

\paragraph{AlphaGRPO.}
AlphaGRPO trains a unified multimodal model to reason about an image
request before generation or diagnose a previous image before
refinement~\cite{huang2026alphagrpo}. A rollout contains a text
trajectory and the image trajectory it conditions. The group
advantage comes from scoring the final image and is shared by the
autoregressive and diffusion objectives. For the refinement task,
the original image also provides a reference score to discourage
edits that make the image worse.

We build on the rubric-based RL supervision introduced by
AlphaGRPO~\cite{huang2026alphagrpo}, specifically its
\textbf{Decompositional Verifiable Reward (DVReward)}. Rather than ask
a multimodal model for one holistic image-quality score, DVReward
decomposes a request into semantic and perceptual-quality questions.
Our implementation adopts this reward construction for diffusion
policies trained with Flow-GRPO or
DiffusionNFT~\cite{liu2025flowgrpo,zheng2025diffusionnft}.

\paragraph{Offline supervision in AlphaGRPO.}
AlphaGRPO synthesizes prompts from pools of objects, attributes,
and relations. It defines 39 task types, such as counting and
attribute binding, and generates 19,500 training prompts spanning
three difficulty levels. The semantic and quality questions for
each prompt are generated and filtered before RL. During training,
the verifier answers those questions for each sampled image.
This pipeline provides the fixed-supervision design for our
comparison. In our adaptive setting, rollout reviews influence
the prompts and questions that enter later updates.

\paragraph{Prompt--rubric pairs.}
For a training prompt $p$, semantic questions $Q^{\mathrm{sem}}$ check
requested content, such as object attributes, spatial relations, and
exact text. Quality questions $Q^{\mathrm{qual}}$ check the visible
integrity of that content, such as object boundaries or character
strokes. Following AlphaGRPO, quality checks are grounded in semantic
anchors rather than unrelated aesthetic preferences. We represent a
training item as
\begin{equation}
  c=(p,Q^{\mathrm{sem}},Q^{\mathrm{qual}},\rho),
  \label{eq:training_item}
\end{equation}
where $\rho$ records the family, source review, and skill revisions
used to construct the pair. These provenance fields support subsequent
reflection; they do not enter the reward formula.

\paragraph{Continuous verification and reward aggregation.}
A frozen multimodal verifier $V$ evaluates each image $x_i$ against
each atomic yes/no question $q$. Following AlphaGRPO's confidence
scoring~\cite{huang2026alphagrpo}, we use its normalized answer-token
probabilities:
\begin{equation}
  a(x_i,q)=\frac{P_V(\mathrm{Yes}\mid x_i,q)}
  {P_V(\mathrm{Yes}\mid x_i,q)+P_V(\mathrm{No}\mid x_i,q)}.
  \label{eq:atomic_score}
\end{equation}
This continuous confidence retains distinctions that a hard yes/no
decision discards. All questions are success predicates, so a higher
yes probability indicates better satisfaction. Semantic and quality
scores are averaged separately, then combined by their geometric mean:
\begin{equation}
  \begin{aligned}
    \bar a^{k}(x_i,c)
    &=\frac{1}{|Q^{k}|}\sum_{q\in Q^{k}}a(x_i,q),
    \quad k\in\{\mathrm{sem},\mathrm{qual}\},\\
    R(x_i,c)
    &=\sqrt{\bar a^{\mathrm{sem}}(x_i,c)\,
             \bar a^{\mathrm{qual}}(x_i,c)}.
  \end{aligned}
  \label{eq:reward}
\end{equation}
The aggregation gives the two channel means equal weight in the
product, regardless of how many questions each channel contains.
For example, a high perceptual-quality score cannot fully compensate
for a low semantic score. This matters when an image renders a
requested object cleanly but places it in the wrong location.
A low geometric mean indicates that at least one channel is weak.
The individual scores identify which requirement was missed and
remain available to the author after the scalar reward is computed.

\paragraph{Policy learning and training feedback.}
For the same prompt, the current sampling policy generates a group
$\{x_i\}_{i=1}^{G}$ with rewards $R_i=R(x_i,c)$.
Flow-GRPO adapts the group-relative policy optimization introduced in
DeepSeekMath~\cite{shao2024deepseekmath}, using advantages
\begin{equation}
  A_i=\frac{R_i-\mu_R}{\sigma_R+\epsilon},
  \qquad
  \mu_R=\frac{1}{G}\sum_{j=1}^{G}R_j,
  \label{eq:group_advantage}
\end{equation}
where $\sigma_R$ is the within-group reward standard deviation and
$\epsilon>0$ ensures numerical stability. These advantages weight its
policy-ratio objective over stochastic denoising transitions, following
the clipped-update principle of PPO~\cite{schulman2017ppo,liu2025flowgrpo}.
DiffusionNFT instead uses reward-derived positive and negative signals
in a forward-process flow-matching objective~\cite{zheng2025diffusionnft};
it does not use the same clipped policy-ratio loss. Our use of
AlphaGRPO concerns DVReward, not its joint optimization of autoregressive
reasoning and diffusion trajectories.

Each image in a prompt group is scored with the same questions.
If an important requirement is absent from the rubric, images that
differ on that requirement can receive similar rewards. Group
normalization in Flow-GRPO rescales the existing differences but
cannot supply the missing comparison. Retaining the atomic scores
alongside the generated images gives the external agent evidence
for deciding which questions need revision. The RL backend updates
only the diffusion policy.

\section{\modelname{}}
\label{sec:method}

\begin{figure*}[!t]
  \centering
  \includegraphics[width=\textwidth]{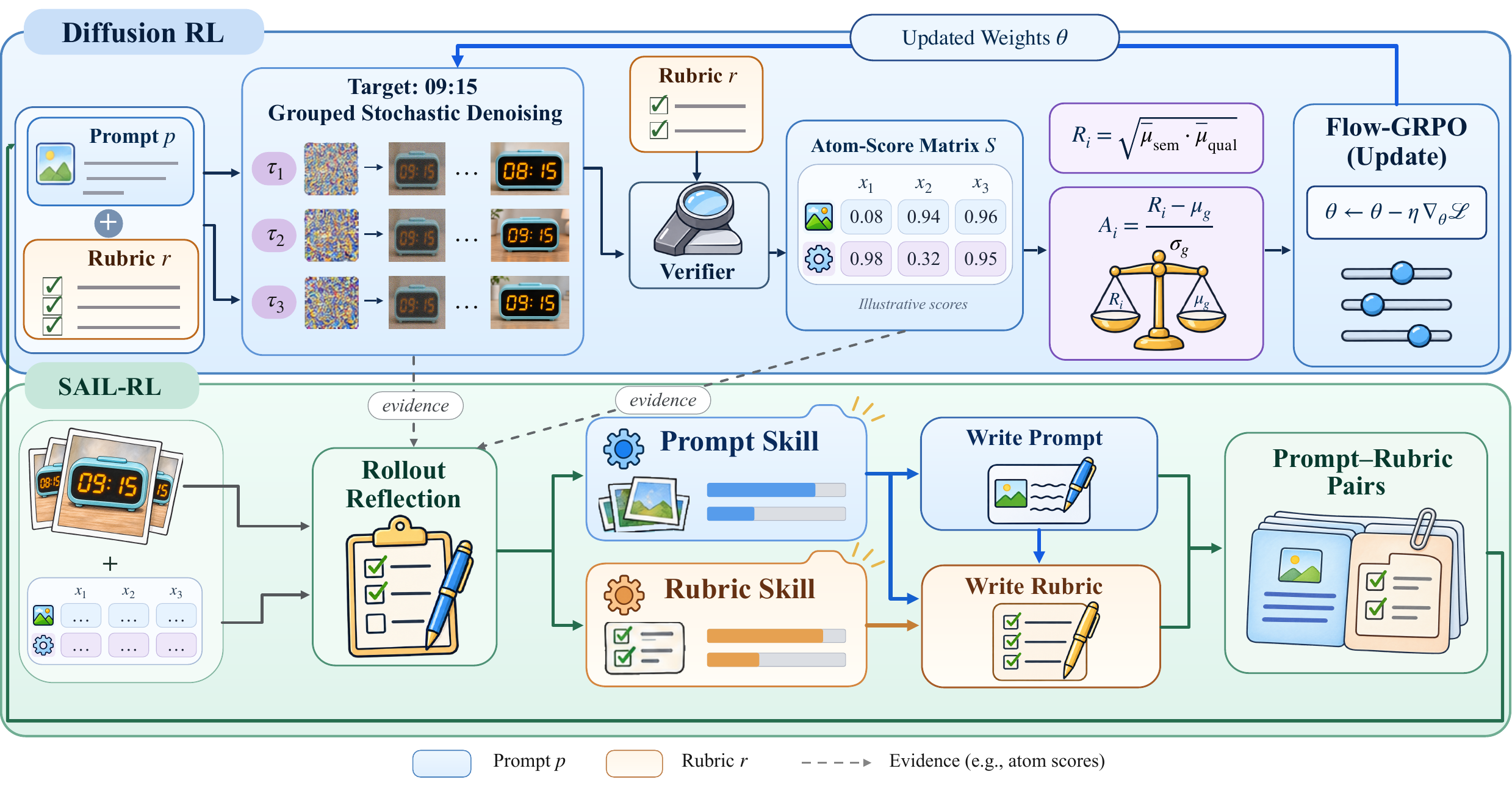}
  \caption{\textbf{Overview of \modelname.}
  The upper loop generates images, scores them with a frozen rubric-based
  verifier, and updates the diffusion model. The lower loop uses rollout
  images and question-level scores to identify generation errors and scoring
  gaps, then revises reusable prompt and rubric skills. These skills guide
  the construction of new prompt--rubric pairs for subsequent training.
  Skills are editable authoring instructions, not independently trained models.}
  \label{fig:method_overview}
\end{figure*}

\ifdefined\SAILARXIV
The \modelname{} harness passes training rollouts to the authoring agent
and feeds the resulting prompt--rubric pairs into subsequent RL updates.
\else
In \modelname{}, the rollouts used for RL also provide evidence for
adapting the training tasks and their scoring criteria.
\fi
Figure~\ref{fig:method_overview} shows how this works. Diffusion RL
updates the generator from the rubric scores. The authoring agent
reviews the same images and individual scores to see which failures
need more practice and which the rubric overlooks. It revises the
Prompt and Rubric Skills accordingly, then uses them to author
pairs for subsequent updates. The generator learns under the same
reward computation and RL objective, with a frozen verifier and agent.

\subsection{Evolving Training Supervision}
\label{sec:skills}

A prompt--rubric pair specifies one task and how to evaluate its
outputs. A skill specifies how to construct further pairs for a
family of related visual tasks. The \textbf{Prompt Skill} guides
which requirements to practice, which ones to combine, and which
scene details can vary. The \textbf{Rubric Skill} translates those
requirements into semantic checks of what the image depicts and
quality checks of how well that content is rendered. For example,
writing the right departure time and rendering the digits clearly
are distinct requirements. A clean rendering of the wrong time
satisfies one but not the other.

Let $D_t$ describe the distribution of training pairs authored at
review $t$. The agent first writes a prompt $p$, then its rubric $Q$:
\begin{equation}
  D_t(p,Q)=D_t^{\mathrm{prompt}}(p)\,
           D_t^{\mathrm{rubric}}(Q\mid p).
  \label{eq:authored_supervision}
\end{equation}
The Prompt Skill shapes which tasks appear in $D_t^{\mathrm{prompt}}$.
The Rubric Skill shapes which questions are written for each task in
$D_t^{\mathrm{rubric}}$. Both skills are textual instructions for a
single agent. Each review can revise the guidance for a task
family~\cite{zhang2025ace,yang2026skillopt} as the generator learns.

A review can recommend what to practice next or revise how tasks
are written across a family. The latter captures guidance that
transfers to new scenes: a text-placement skill can require each
string to appear on its intended surface without prescribing a
particular board, label, or layout.

\subsection{Co-Evolving Prompt and Rubric Skills}
\label{sec:reflection}

\textbf{Rollout Reflection.}
An aggregate reward cannot tell the agent whether an image is wrong
or the rubric overlooks the mistake. The agent compares multiple
images for the same prompt with their question-level scores. Images
that satisfy a requirement show that the model can sometimes meet
it; images that miss it show which parts of the task still fail.
Looking at individual questions alongside these differences tells
the agent which of those failures the reward already recognizes.
This is how the agent turns rollout feedback into guidance for
future supervision rather than just a ranking of past
images~\cite{agrawal2025gepa,wu2026seed}.

If the group repeatedly misses a requirement and the corresponding
question already penalizes it, the agent can revise the Prompt Skill
to revisit that requirement in different contexts. If the group
instead satisfies a requirement reliably, further practice can
combine it with another requirement rather than merely rephrasing
the same task. Conversely, if the images show a visible mistake that
the existing questions do not distinguish, making the prompts harder
is not the immediate remedy. The Rubric Skill needs to specify the
missing check. When a visibly correct image receives a low score, the
agent instead checks for ambiguity or unreliable verification.

For two images $x_i$ and $x_j$ sampled from the same prompt $p$, write
$R(x;p,Q)$ for the same DVReward in Eq.~\eqref{eq:reward}, omitting
the item's provenance. Their reward difference is
\begin{equation}
  \Delta R_{ij}(Q)=R(x_i;p,Q)-R(x_j;p,Q).
  \label{eq:rubric_reward_gap}
\end{equation}
A small gap can mean the images perform similarly or the questions
miss a visible difference. In the second case, changing $Q$ can
separate their rewards even with the images and verifier held fixed.
The agent uses images to tell these cases apart, rather than seeking
larger score variation for its own sake.
These training groups diagnose the current model and task;
Section~\ref{sec:experiments} evaluates generalization separately.

Figures~\ref{fig:supervision_example} and~\ref{fig:prompt_skill_evolution}
show these changes separately for text rendering.

\ifdefined\AIRCVPR
  \ifdefined\SAILARXIV\else
    \ifdefined\AIRCVPR
  \providecommand{\firstplace}[1]{\textbf{#1}}
  \providecommand{\secondplace}[1]{#1}
  \def\sailresultrow{\rowcolor{mitblue}\cellcolor{white}}
\else
  \providecommand{\firstplace}[1]{\textcolor{mydarkred}{\textbf{#1}}}
  \providecommand{\secondplace}[1]{\textcolor{cvprblue}{\textbf{#1}}}
  \def\sailresultrow{}
\fi
\begin{table*}[!tb]
\centering
\setlength{\tabcolsep}{3pt}
\renewcommand{\arraystretch}{1.2}
\resizebox{\textwidth}{!}{%
\begin{tabular}{llccccccccc}
\toprule
\textbf{RL Algorithm} & \textbf{Method} & \textbf{GenEval} & \textbf{\makecell{GenEval2\\AM}} & \textbf{\makecell{GenEval2\\GM}} & \textbf{\makecell{CVTG\\WA}} & \textbf{LongText} & \textbf{OneIG} & \textbf{HPSv3} & \textbf{WISE} & \textbf{Average} \\
\midrule
\multicolumn{2}{l}{FLUX.2 Base \textit{(before RL)}} & 76.33 & 66.41 & 22.15 & 48.43 & 59.60 & 49.67 & 9.92 & 38.10 & 46.33 \\
\midrule
 & AlphaGRPO & \secondplace{89.77} & \secondplace{78.26} & \secondplace{36.10} & \secondplace{41.73} & \secondplace{57.79} & \secondplace{49.71} & \secondplace{10.19} & \secondplace{42.50} & \secondplace{50.76} \\
\sailresultrow\multirow{-2}{*}{DiffusionNFT} & \textbf{\modelname{}} & \firstplace{89.87} & \firstplace{80.08} & \firstplace{39.92} & \firstplace{59.53} & \firstplace{65.27} & \firstplace{51.43} & \firstplace{11.03} & \firstplace{43.80} & \firstplace{55.12} \\
\midrule
 & AlphaGRPO & \secondplace{83.43} & \secondplace{72.42} & \secondplace{27.92} & \secondplace{49.77} & \secondplace{62.73} & \secondplace{50.06} & \secondplace{10.82} & \secondplace{40.60} & \secondplace{49.72} \\
\sailresultrow\multirow{-2}{*}{Flow-GRPO} & \textbf{\modelname{}} & \firstplace{84.90} & \firstplace{73.82} & \firstplace{29.04} & \firstplace{55.81} & \firstplace{62.80} & \firstplace{50.57} & \firstplace{10.93} & \firstplace{42.60} & \firstplace{51.31} \\
\midrule
\multicolumn{2}{l}{Z-Image Base \textit{(before RL)}} & 68.73 & 76.04 & 33.99 & 63.96 & 80.17 & 55.01 & 9.44 & 49.80 & 54.64 \\
\midrule
 & AlphaGRPO & \secondplace{75.06} & \secondplace{80.78} & \secondplace{42.54} & \secondplace{66.33} & \secondplace{82.18} & \secondplace{54.80} & \firstplace{10.44} & \secondplace{50.00} & \secondplace{57.77} \\
\sailresultrow\multirow{-2}{*}{DiffusionNFT} & \textbf{\modelname{}} & \firstplace{76.67} & \firstplace{84.16} & \firstplace{44.12} & \firstplace{70.93} & \firstplace{85.72} & \firstplace{55.00} & \secondplace{10.10} & \firstplace{51.00} & \firstplace{59.71} \\
\midrule
 & AlphaGRPO & \secondplace{72.08} & \secondplace{79.64} & \secondplace{39.87} & \secondplace{64.81} & \secondplace{81.98} & \secondplace{54.52} & \secondplace{9.88} & \secondplace{50.00} & \secondplace{56.60} \\
\sailresultrow\multirow{-2}{*}{Flow-GRPO} & \textbf{\modelname{}} & \firstplace{74.59} & \firstplace{81.72} & \firstplace{41.68} & \firstplace{68.36} & \firstplace{84.39} & \firstplace{54.83} & \firstplace{10.04} & \firstplace{50.80} & \firstplace{58.30} \\
\bottomrule
\end{tabular}}
\caption{Post-training results on FLUX.2 and Z-Image with DiffusionNFT
or Flow-GRPO. The base rows report scores before RL. Within each
model--optimizer pair, the AlphaGRPO-style baseline uses fixed
prompt--rubric pairs, while \modelname{} adapts them during training.
Both methods use the same verifier, reward computation, and RL update.
Average is the unweighted mean of the eight scores in their original
units.
\ifdefined\AIRCVPR
The better score in each pair is bolded.
\else
The better and lower scores in each pair are shown in red and blue,
respectively.
\fi}
\label{tab:flux2_combined}
\end{table*}

  \fi
\fi

\textbf{Skill-Guided Authoring.}
The agent applies the Prompt Skill first to specify the new task.
It then applies the Rubric Skill to turn the requirements in that
prompt into observable checks. This order ties the reward criteria
to the particular entities, attributes, and relations requested.

The two skills are coupled by the visual requirement, not by a rule
that both must change at every review. A precise rubric can still
work when the task needs more varied practice, and a revised question
can improve scoring on a task that already exposes the right errors.

The authored pairs feed subsequent diffusion RL. All images in a
prompt group share its rubric, and the resulting images and scores
inform the next review. Skill revisions affect training through
these pairs, without changing the loss or the verifier. The agent
and its skills are not required at inference.

\subsection{Maintaining Skills Across Reviews}
\label{sec:memory}

Repeatedly targeting recent errors can narrow the agent's authoring.
A correction that makes one task easier to score can make later
prompts sound like checklists if it is applied indiscriminately.
The \textbf{Golden Wiki} and fixed family skills provide a stable
reference for authoring. They preserve the distinction between a
natural image request and a scoring question: the prompt should
specify the intended scene, while the rubric spells out the visual
evidence needed to check it. Online revisions add guidance for
specific failures without replacing this reference.

\textbf{Review Memory} passes compact lessons across
reviews~\cite{shinn2023reflexion,zhang2025ace}, so the agent need not
rediscover the same writing or scoring problem in every batch.
The useful unit of memory is the lesson, not the full trace: a
later review needs to know what the previous questions missed and
what guidance changed, rather than revisit every image from that
round. The latest rollout still determines whether the lesson
applies to the task at hand.
Authoring errors can accumulate across reviews. A later review can
reuse a mistaken diagnosis or carry forward guidance that no longer
fits the current generator, propagating it into new prompt--rubric
pairs. We periodically archive a summary and clear the
active review state, including accumulated revisions. A short
cooldown draws training pairs from the base source before the agent
resumes authoring from fixed guidance. This clears accumulated
authoring context without resetting the generator or optimizer, so
training continues while the agent reassesses what the current
model needs to practice.

\section{Experiments}
\label{sec:experiments}

\subsection{Experimental Setup}
\ifdefined\AIRCVPR
  \ifdefined\SAILARXIV\else
    \ifdefined\AIRCVPR
  \newenvironment{sailskilltable}{%
    \tabularx{\linewidth}{@{}l>{\raggedright\arraybackslash}Xrrrrr@{}}%
  }{\endtabularx}
\else
  \newenvironment{sailskilltable}{%
    \csname tabular*\endcsname{\linewidth}{@{\extracolsep{\fill}}llrrrrr@{}}%
  }{\csname endtabular*\endcsname}
\fi
\ifdefined\AIRCVPR
  \def\sailskillrows{%
 & AlphaGRPO & 83.43 & 72.42 & 49.77 & 50.06 & 63.92 \\
 & Prompt evolution + fixed Rubric Skills & 84.23 & 72.78 & 52.04 & 50.13 & 64.80 \\
 & Fixed Prompt Skills + Rubric evolution & 83.81 & 73.19 & 51.88 & 50.25 & 64.78 \\
\rowcolor{mitblue}\cellcolor{white}\multirow{-4}{*}{FLUX.2} & \textbf{Ours (\modelname{})} & \textbf{84.90} & \textbf{73.82} & \textbf{55.81} & \textbf{50.57} & \textbf{66.28} \\
\midrule
 & AlphaGRPO & 72.08 & 79.64 & 64.81 & 54.52 & 67.76 \\
 & Prompt evolution + fixed Rubric Skills & 73.41 & 80.02 & 65.96 & 54.68 & 68.52 \\
 & Fixed Prompt Skills + Rubric evolution & 72.83 & 80.48 & 66.76 & 54.61 & 68.67 \\
\rowcolor{mitblue}\cellcolor{white}\multirow{-4}{*}{Z-Image} & \textbf{Ours (\modelname{})} & \textbf{74.59} & \textbf{81.72} & \textbf{68.36} & \textbf{54.83} & \textbf{69.88} \\
  }
\else
  \def\sailskillrows{%
\multirow{4}{*}{FLUX.2} & AlphaGRPO & 83.43 & 72.42 & 49.77 & 50.06 & 63.92 \\
 & Prompt evolution + fixed Rubric Skills & 84.23 & 72.78 & 52.04 & 50.13 & 64.80 \\
 & Fixed Prompt Skills + Rubric evolution & 83.81 & 73.19 & 51.88 & 50.25 & 64.78 \\
 & \textbf{Ours (\modelname{})} & 84.90 & 73.82 & 55.81 & 50.57 & 66.28 \\
\midrule
\multirow{4}{*}{Z-Image} & AlphaGRPO & 72.08 & 79.64 & 64.81 & 54.52 & 67.76 \\
 & Prompt evolution + fixed Rubric Skills & 73.41 & 80.02 & 65.96 & 54.68 & 68.52 \\
 & Fixed Prompt Skills + Rubric evolution & 72.83 & 80.48 & 66.76 & 54.61 & 68.67 \\
 & \textbf{Ours (\modelname{})} & 74.59 & 81.72 & 68.36 & 54.83 & 69.88 \\
  }
\fi
\begin{table*}[!t]
\centering
\begin{minipage}{\paperablationwidth}
\centering
\small
\setlength{\tabcolsep}{2.5pt}
\renewcommand{\arraystretch}{1.2}
\begin{sailskilltable}
\toprule
\textbf{Model} & \textbf{Setting} & \textbf{GenEval} &
\makecell[r]{\textbf{GenEval2}\\\textbf{AM}} &
\makecell[r]{\textbf{CVTG}\\\textbf{WA}} & \textbf{OneIG} & \textbf{Average} \\
\midrule
\sailskillrows
\bottomrule
\end{sailskilltable}
\caption{Prompt and Rubric Skill ablations on FLUX.2 and Z-Image
with Flow-GRPO. The AlphaGRPO baseline uses fixed prompt--rubric pairs.
Each single-skill variant updates one set of authoring instructions
while holding the other fixed. Full \modelname{} updates both sets of
instructions. Average is the unweighted mean of the four reported
metrics.}
\label{tab:skill_evolution_ablation}
\end{minipage}
\end{table*}

  \fi
\fi

\paragraph{Models and baselines.}
We post-train FLUX.2 Klein Base 4B~\cite{bfl2026flux2klein} and
Z-Image Base~\cite{zimageteam2025zimage} using
DiffusionNFT~\cite{zheng2025diffusionnft} or Flow-GRPO~\cite{liu2025flowgrpo}.
For each model and RL algorithm, the primary comparison is with an
AlphaGRPO-style baseline~\cite{huang2026alphagrpo} that trains on a fixed
pool of prompt--rubric pairs. \modelname{} adapts this training supervision
while retaining the underlying RL update and rubric scoring procedure.
The pretrained base models provide a separate reference before RL;
we measure the benefit of adaptive supervision against AlphaGRPO
within each model--algorithm pair.

\paragraph{Training.}
Both FLUX.2 and Z-Image use $512\times512$ images and CFG~4.
We train every RL configuration for 1,000 steps, with 16 prompts
and 14 images per prompt in each update. This gives 224 images per
update. We use two nodes with eight NVIDIA H100 GPUs
each: seven GPUs per node generate rollouts and update the policy,
and one GPU per node serves the reward verifier.

\paragraph{Agent and verifier.}
We score rollouts with AlphaGRPO's DVReward using a frozen
Qwen3-VL-30B-A3B-Instruct verifier~\cite{qwen2025qwen3vl}.
\modelname{} uses OpenAI Codex~\cite{openai2025codex} with GPT-5.6-Sol
to review rollout images and question-level scores every ten updates
outside cooldown periods. The agent is used only during training.

\ifdefined\SAILARXIV\else
  \ifdefined\SAILARXIV
  \begin{table*}[!ht]
\else
  \begin{table*}[!t]
\fi
\centering
\begin{minipage}{\paperablationwidth}
\centering
\small
\setlength{\tabcolsep}{2.5pt}
\renewcommand{\arraystretch}{1.2}
\begin{tabular*}{\linewidth}{@{\extracolsep{\fill}}llrrrrr@{}}
\toprule
\textbf{Model} & \textbf{Agent} & \textbf{GenEval} &
\makecell[r]{\textbf{GenEval2}\\\textbf{AM}} &
\makecell[r]{\textbf{CVTG}\\\textbf{WA}} & \textbf{OneIG} & \textbf{Average} \\
\midrule
\multirow{3}{*}{FLUX.2} & Claude Code (Opus 5.5) & 84.61 & 73.68 & 55.83 & 50.49 & 66.15 \\
 & Codex (GPT-5.6-Sol) & 84.90 & 73.82 & 55.81 & 50.57 & 66.28 \\
 & Codex (GPT-6.1-Sol) & 84.75 & 73.53 & 55.49 & 50.70 & 66.12 \\
\midrule
\multirow{3}{*}{Z-Image} & Claude Code (Opus 5.5) & 74.32 & 81.96 & 67.91 & 55.01 & 69.80 \\
 & Codex (GPT-5.6-Sol) & 74.59 & 81.72 & 68.36 & 54.83 & 69.88 \\
 & Codex (GPT-6.1-Sol) & 74.88 & 81.49 & 68.71 & 54.68 & 69.94 \\
\bottomrule
\end{tabular*}
\caption{Comparison of training-time authoring agents on FLUX.2 and
Z-Image with Flow-GRPO. Each row reports the resulting generator's
scores when the specified Codex or Claude Code configuration authors
prompts and rubrics during training. Average is the unweighted mean
of the four reported metrics.}
\label{tab:agent_backbone_ablation}
\end{minipage}
\end{table*}

\fi

\paragraph{Task families.}
We define 39 task families before training. Each family starts with
a preset Prompt Skill and a preset Rubric Skill, which guide task
construction and the corresponding semantic and quality checks.
Reviews can revise the active guidance for a family, while its
preset skills remain unchanged. A training group shares one prompt
and one rubric across all 14 sampled images. A review can use their
question-level scores to identify whether a missed requirement was
already reflected in the reward. After a periodic reset, training
continues on pairs from the base source during cooldown, then
returns to agent-authored pairs as described in
Section~\ref{sec:memory}.

\paragraph{Evaluation.}
The base models are evaluated before RL. We use 20 function evaluations
(NFE) per image for FLUX.2 and 16 for Z-Image. The training curves cover
initialization through step 1,000.

\paragraph{Benchmarks.}
We use GenEval~\cite{ghosh2023geneval} to test object composition
and report both arithmetic and geometric means of GenEval2 Soft-TIFA
scores~\cite{kamath2025geneval2} for compositional alignment.
For text rendering, CVTG word accuracy~\cite{tai2025textcrafter}
measures word-level fidelity, and LongText-EN~\cite{geng2025xomni}
covers longer requests with multiple strings. OneIG-EN~\cite{chang2025oneig}
covers a broader range of image-generation tasks, and
WISE~\cite{niu2025wise} tests requests that require world knowledge.
We report predicted preference with HPSv3~\cite{ma2025hpsv3} in the
main comparison and HPSv2.1~\cite{wu2023hpsv2} in the training curves.
The table averages weight each displayed score equally in its original
units, using eight scores in Table~\ref{tab:flux2_combined} and four
in the ablation tables.

\ifdefined\AIRCVPR\else
  
\fi

\subsection{Main Results}
\ifdefined\SAILARXIV
  
\fi
\paragraph{Comparison with fixed supervision.}
We test whether adaptive supervision improves post-training across
generators and optimizers. Within each pair in
Table~\ref{tab:flux2_combined}, the verifier and RL update are shared.
The eight-metric average increases in all four
comparisons, by 1.59 to 4.36 points. On FLUX.2, the average rises
from 50.76 to 55.12 with DiffusionNFT and from 49.72 to 51.31 with
Flow-GRPO. On Z-Image, the gains are closer in size, at 1.94 and
1.70 points, respectively. The size of the gain varies with the
model and optimizer, while its direction is consistent across all
four settings. Adapting the training pairs therefore improves
results across both generators under the same reward computation.

\ifdefined\AIRCVPR\else
  
\fi

\paragraph{Results by benchmark.}
We examine which capabilities account for the overall gains.
CVTG word accuracy increases by 3.55 to 17.80 points across the four
comparisons. On FLUX.2 with DiffusionNFT, fixed-supervision RL lowers
CVTG from 48.43 to 41.73, while \modelname{} reaches 59.53. On
Z-Image with the same optimizer, fixed supervision already raises
CVTG from 63.96 to 66.33, and \modelname{} reaches 70.93. LongText-EN
responds differently on FLUX.2 with Flow-GRPO: CVTG rises by 6.04
points, while LongText-EN changes from 62.73 to 62.80.

All four comparisons show higher GenEval2 AM and GM scores. On
FLUX.2 with DiffusionNFT, GenEval changes from 89.77 to 89.87, while
GenEval2 GM rises from 36.10 to 39.92. On Z-Image with the same
optimizer, AM rises by 3.38 points and GM by 1.58. The gains in
compositional alignment are visible under both aggregations.
OneIG-EN and WISE also rise in each pair.
On Z-Image, HPSv3 rises by 0.16 with Flow-GRPO and falls by 0.34
with DiffusionNFT, even though both configurations improve text
rendering and composition. The gains are most consistent for text
rendering and compositional alignment. The preference results
depend more on the training configuration.

\paragraph{Training curves.}
To see when the gains emerge, we compare FLUX.2 with Flow-GRPO at
matched steps and rollout budgets (Figure~\ref{fig:training_trends}).
\modelname{} moves ahead before
the final checkpoint and finishes higher on all plotted metrics,
including HPSv2.1~\cite{wu2023hpsv2}. GenEval2 AM separates early
and stays ahead. LongText-EN fluctuates more between checkpoints,
with a clearer gap by the final evaluation. The gains are already
visible at intermediate checkpoints and persist to the final one.

\ifdefined\SAILARXIV\else
  \paperwrapspace{23}
\fi
\subsection{Ablation Studies}
\label{sec:ablations}
\ifdefined\SAILARXIV
  
\fi

\paragraph{Skill ablations.}
We compare separate and joint skill updates under Flow-GRPO
(Table~\ref{tab:skill_evolution_ablation}). Both single-skill
variants improve the four-metric average over fixed supervision on
both generators. Among these variants, Prompt-only scores higher
on GenEval and Rubric-only scores higher on GenEval2 AM for both
generators. Joint updates score highest on all four metrics,
raising the average over the stronger single-skill variant by
1.48 points on FLUX.2 and 1.21 on Z-Image.

The stronger single-skill variant for word accuracy depends on the
generator. Prompt-only leads on FLUX.2 (52.04 versus 51.88), while
Rubric-only leads on Z-Image (66.76 versus 65.96). Updating both
skills improves on the stronger single-skill result in each
case, reaching 55.81 and 68.36, respectively. This pattern supports
adapting what the model practices together with how its outputs
are scored.
\paperwrapclear

\ifdefined\SAILARXIV
  \Needspace{5\baselineskip}
\else
  \paperwrapspace{18}
  \ifdefined\SAILARXIV
  \begin{figure}[!ht]
\else
  \begin{papercolumnfigure}[15]{l}
\fi
  \centering
  {\scriptsize
   \textcolor[HTML]{76B900}{\rule[0.45ex]{1.2em}{0.8pt}}\,\modelname{} (full)
   \quad
   \textcolor[HTML]{777777}{\rule[0.45ex]{0.3em}{0.8pt}\,%
     \rule[0.45ex]{0.3em}{0.8pt}\,\rule[0.45ex]{0.3em}{0.8pt}}\,%
   Without skill maintenance\par}
  \ifdefined\SAILARXIV
    \smallskip
    \includegraphics[width=\linewidth]{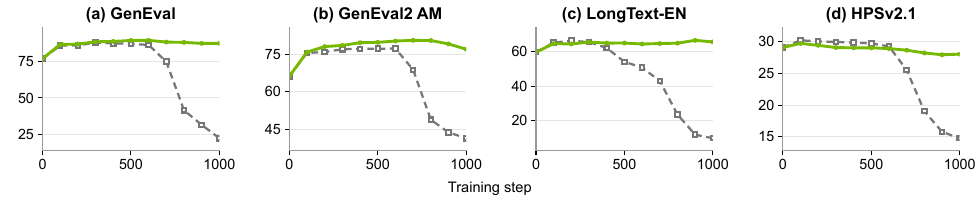}
  \else
    \includegraphics[width=\linewidth,trim={0 0 0 13bp},clip]{figures/reset_comparison.pdf}
  \fi
  \caption{Training with and without skill maintenance on FLUX.2
  with DiffusionNFT. The gray run omits the procedure in
  Section~\ref{sec:memory} and declines late in training across all
  four metrics. Full \modelname{} sustains higher scores.}
  \label{fig:reset_comparison}
\ifdefined\SAILARXIV
  \end{figure}
\else
  \end{papercolumnfigure}
\fi

\fi

\paragraph{Accumulation of authoring errors.}
An agent can build on earlier reviews, but an incorrect diagnosis
can also become guidance for later prompts and rubrics. If later
reviews keep building on that guidance, its effects can compound.
To limit this accumulation, we retain useful lessons between
reviews and periodically clear active revisions
(Section~\ref{sec:memory}).
To test whether maintenance limits late-stage degradation, we toggle
the procedure on FLUX.2 with DiffusionNFT and hold the other settings
fixed (Figure~\ref{fig:reset_comparison}). Without maintenance,
LongText-EN declines first, followed by the composition and HPSv2.1
scores. With maintenance, the generator sustains higher scores
late in training. Maintenance thus mitigates the decline
consistent with errors accumulating across reviews. Since both runs
use the same reflection and authoring procedure, this comparison
isolates the effect of maintaining the accumulated guidance.
\ifdefined\SAILARXIV
  \ifdefined\SAILARXIV
  \begin{figure}[!ht]
\else
  \begin{papercolumnfigure}[15]{l}
\fi
  \centering
  {\scriptsize
   \textcolor[HTML]{76B900}{\rule[0.45ex]{1.2em}{0.8pt}}\,\modelname{} (full)
   \quad
   \textcolor[HTML]{777777}{\rule[0.45ex]{0.3em}{0.8pt}\,%
     \rule[0.45ex]{0.3em}{0.8pt}\,\rule[0.45ex]{0.3em}{0.8pt}}\,%
   Without skill maintenance\par}
  \ifdefined\SAILARXIV
    \smallskip
    \includegraphics[width=\linewidth]{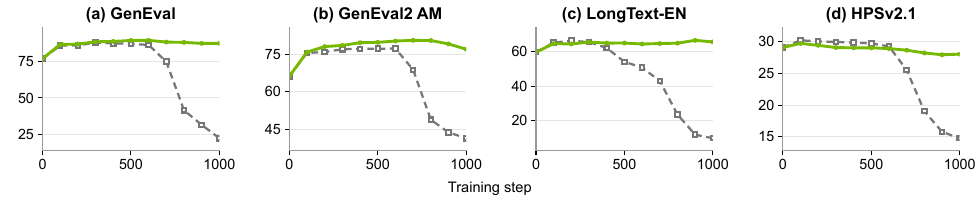}
  \else
    \includegraphics[width=\linewidth,trim={0 0 0 13bp},clip]{figures/reset_comparison.pdf}
  \fi
  \caption{Training with and without skill maintenance on FLUX.2
  with DiffusionNFT. The gray run omits the procedure in
  Section~\ref{sec:memory} and declines late in training across all
  four metrics. Full \modelname{} sustains higher scores.}
  \label{fig:reset_comparison}
\ifdefined\SAILARXIV
  \end{figure}
\else
  \end{papercolumnfigure}
\fi

\fi
\paperwrapclear

\ifdefined\SAILARXIV
  
\fi
\paragraph{Authoring agent.}
We test whether the gains from \modelname{} generalize across
authoring agents on both generators with Flow-GRPO
(Table~\ref{tab:agent_backbone_ablation}). We keep the workflow
for updating skills and authoring training pairs fixed across
agent configurations. All three tested
configurations, spanning Codex and Claude Code, improve the
four-metric average on both FLUX.2 and Z-Image. Scores range from
66.12 to 66.28 on FLUX.2 and from 69.80 to 69.94 on Z-Image,
compared with 63.92 and 67.76 under fixed supervision. Within each
generator, the spread across agents is at most 0.16 points,
and the smallest gain over fixed supervision is 2.04 points.
Even the smallest gain over fixed supervision exceeds the spread
among agents by more than an order of magnitude. The gains of
\modelname{} thus hold across all tested authoring agents on
both generators.

\FloatBarrier

\section{Conclusion}
\label{sec:conclusion}

Fixed prompts and rubrics can fall behind as a generator learns.
\ifdefined\SAILARXIV
In \modelname{}, a training-time harness for diffusion RL, an agent uses
rollout images and question-level scores to refine Prompt and Rubric Skills
and adapt training prompts and rubrics to the generator's evolving weaknesses.
\else
\modelname{} uses a training-time agent to review generated images
and question-level scores, then refine reusable Prompt and Rubric
Skills so that future training tasks expose the model's remaining
errors and the scoring criteria distinguish them.
\fi
On FLUX.2 and
Z-Image, this adaptive supervision improves results over fixed,
handcrafted prompts and rubrics. With the same RL optimizer on
FLUX.2, final CVTG word accuracy rises from 41.73 to 59.53, and
GenEval2 GM rises from 36.10 to 39.92. These results show how rollout
feedback can guide both what a diffusion model practices and how
its outputs are scored during RL post-training.

\FloatBarrier
{\small
  \bibliographystyle{unsrt}
  \bibliography{arxiv}
}

\clearpage
\appendix
\section*{Supplementary Material}
\setcounter{figure}{0}
\setcounter{table}{0}
\renewcommand{\thefigure}{S\arabic{figure}}
\renewcommand{\thetable}{S\arabic{table}}
\renewcommand{\theHfigure}{supp.\arabic{figure}}
\renewcommand{\theHtable}{supp.\arabic{table}}
\section{Additional Implementation Details}
\label{sec:supp_implementation}

This supplement describes how \modelname{} constructs training supervision,
passes rollout evidence to the authoring agent, and maintains its guidance
across reviews. We also provide condensed agent instructions and examples
of the family skills. The experimental setting follows the main paper,
with 1,000 training updates for each model--optimizer configuration.

\subsection{Training and review schedule}

We post-train FLUX.2 Klein Base 4B and Z-Image Base with Flow-GRPO or
DiffusionNFT. Each update uses 16 prompts and 14 images per prompt,
giving 224 generated images. Across 1,000 updates, this corresponds to
224,000 rollout images per configuration. Images have resolution
$512\times512$, and the classifier-free guidance scale is 4.
Two nodes with eight NVIDIA H100 GPUs each support policy training and
reward evaluation. On each node, seven GPUs are assigned to the policy
and one to the frozen Qwen3-VL-30B-A3B-Instruct verifier.

The authoring agent reviews recent training evidence every ten updates
outside cooldown periods. The default author is Codex with GPT-5.6-Sol.
The authoring-agent comparison additionally uses Codex with GPT-6.1-Sol
and Claude Code with Opus 5.5. The generated prompt--rubric pairs enter
subsequent updates, so the feedback available at a review comes from
images already generated during training. Table~\ref{tab:supp_settings}
summarizes the shared settings.

\begin{table}[ht]
\centering
\caption{Training and supervision settings. The 1,000-update horizon
matches the experiments reported in the main paper. Review cadence
applies outside the maintenance cooldown.}
\label{tab:supp_settings}
\begin{tabular}{ll}
\toprule
Setting & Value \\
\midrule
Training updates & 1,000 \\
Prompts per update & 16 \\
Images per prompt & 14 \\
Images per update & 224 \\
Image resolution & $512\times512$ \\
Classifier-free guidance scale & 4 \\
Preset task families & 39 \\
Review cadence & Every 10 updates \\
Maintenance interval & 200 updates \\
Cooldown length & 10 updates \\
Verifier & Qwen3-VL-30B-A3B-Instruct \\
Default authoring agent & Codex with GPT-5.6-Sol \\
\bottomrule
\end{tabular}
\end{table}

\subsection{Training items and provenance}

A training item contains a prompt, semantic questions, quality questions,
and provenance. Each semantic question refers to a visible obligation
in the prompt. Each quality question identifies the semantic requirement
whose rendering it evaluates. Provenance records the family, source
review, and skill revision used to author the item. These fields connect
a later diagnosis to the guidance that produced the training task.

All 14 images in a group share the same prompt and rubric. The verifier
returns a continuous confidence for each yes/no question, using the
normalized probabilities of the two answer tokens. We average the
semantic and quality confidences separately and take the geometric mean
of the two channel scores, following the main paper. The stored evidence
retains the individual question scores as well as the final reward.
Consequently, a review can inspect whether a low reward comes from
content fidelity, rendering quality, or a particular question.

\section{Task Families and Skill Representation}
\label{sec:supp_skills}

The 39 preset families organize related visual requirements.
Table~\ref{tab:supp_families} lists the inventory, grouped for readability.
A family provides a shared vocabulary for reviewing failures and reusing
a correction across scenes. For instance, guidance about matching a
string to its carrier can apply to a noticeboard, a book cover, or a
product label.

\begin{table}[ht]
\centering
\caption{The 39 task families. Combined families join a core requirement
with spatial or attribute constraints. Each entry corresponds to one
family in the preset skill bundle.}
\label{tab:supp_families}
\small
\begin{tabularx}{\linewidth}{@{}lX@{}}
\toprule
Group & Families \\
\midrule
Text and appearance & Text, real-world scenes, style. \\
Spatial relations & 2D spatial relations, 3D spatial relations. \\
Action combinations & Action with 2D relations, 3D relations, color, or texture. \\
Color combinations & Color with 2D relations, 3D relations, or texture. \\
Comparison & Comparison, comparison with 2D relations, 3D relations, color, or texture. \\
Differentiation & Differentiation, differentiation with 2D relations, 3D relations, color, or texture. \\
Negation & Negation, negation with 2D relations, 3D relations, color, or texture. \\
Numeracy & Numeracy, numeracy with 2D relations, 3D relations, color, or texture. \\
Shape combinations & Shape with 2D relations, 3D relations, color, or texture. \\
Texture combinations & Texture with 2D relations, 3D relations, or color. \\
\bottomrule
\end{tabularx}
\end{table}

\subsection{Prompt and Rubric Skills}

Each family skill contains a Prompt Skill and a Rubric Skill, with
separate semantic and quality guidance inside the latter. The Prompt
Skill defines the family, the range of scene constructions, and rules
for expressing its requirements. The semantic guidance specifies how
to decompose those requirements into observable claims. The quality
guidance describes rendering failures associated with the claims and
how to attach the corresponding questions.

The preset bundle also contains family reference statistics and a
Golden Wiki. Reference statistics guide the difficulty and question
budgets of authored items. The Golden Wiki supplies shared principles
for coherent scene construction, explicit visual requirements, and
questions grounded in the prompt. Online revisions add local guidance
to the preset family skill. The revision record identifies which
section it changes and the rollout groups supporting that change.

\subsection{Text-family skill excerpts}

The following excerpts come from the preset text-family skill and
show how the three kinds of guidance fit together. The boxes retain selected rules from the skill.

\begin{tcolorbox}[colback=gray!4,colframe=gray!55,colbacktitle=gray!12,coltitle=black,boxrule=0.4pt,
  arc=0pt,breakable,title={Prompt Skill for text rendering}]
Anchor each text string to a named support or region, such as a sign,
page, panel, placard, label, wall, or object surface.

Use quoted literal text and specify line order, side, height,
centering, or relative size whenever multiple strings could be confused.

Include a grounded scene context---natural, interior, urban,
commercial, whimsical, or stylized---so the text is visually integrated
rather than floating.
\end{tcolorbox}

\begin{tcolorbox}[colback=gray!4,colframe=gray!55,colbacktitle=gray!12,coltitle=black,boxrule=0.4pt,
  arc=0pt,breakable,title={Rubric Skill for text rendering}]
\textbf{Semantic.} Prioritize literal text verification by creating
a separate question for each quoted word, phrase, label, timestamp,
or major line that must appear. Check the specified carrier and
position where applicable. Split exact wording from color, font,
size, placement, and readability.

\textbf{Quality.} Attach a quality question to the most direct
semantic requirement. Use distinct visible failure modes, such as
malformed characters and blur, when they can be assessed separately.
Connect text-legibility checks to the corresponding text requirement.
\end{tcolorbox}

During preparation of the preset skill bundle, the text-family
evolution record includes an edit that strengthens semantic atomicity. Its motivation was that a question could combine
material and object properties even when the required number of
questions was satisfied. The added rule separates independently
asserted count, material, color, state, and relation claims. This
example shows how a skill edit can improve the structure of future
questions across a family.

\subsection{Golden Wiki examples}
\label{sec:supp_wiki_examples}

The Golden Wiki provides shared authoring principles across the 39
families. A family skill applies these principles to a particular
visual requirement, such as text placement or counting. The following
examples summarize rules in the preset Golden Wiki for constructing
tasks, writing questions, and revising skills.

\begin{tcolorbox}[colback=gray!4,colframe=gray!55,colbacktitle=gray!12,coltitle=black,boxrule=0.4pt,
  arc=0pt,breakable,title={Golden Wiki example for prompt construction}]
Choose a coherent visual task before expressing it as natural, dense
prose. Specify each scored visual fact unambiguously so that the
rubric can check it from the image.

Preserve the family's range of task difficulty, prompt length, and
information density. Construct fresh scenes with varied content and
spatial organization.
\end{tcolorbox}

These rules connect prompt diversity with answerability. A text task
can change its setting and text carriers while still stating exactly
which inscription belongs on each surface. The family skill supplies
the more specific rules for expressing those assignments.

\begin{tcolorbox}[colback=gray!4,colframe=gray!55,colbacktitle=gray!12,coltitle=black,boxrule=0.4pt,
  arc=0pt,breakable,title={Golden Wiki example for rubric construction}]
Derive semantic questions from the finalized prompt's explicit visible
obligations. Use atomic yes/no questions that can be answered from
the generated image.

Semantic questions assess the requested content. Quality questions
assess how well an associated semantic requirement is rendered.
Attach each quality question to an existing semantic parent.
\end{tcolorbox}

For example, a semantic question can check the wording on a requested
sign, and its quality question can assess whether the characters are
clearly formed. Recording their relationship lets the reviewer relate
a rendering defect to the requirement being evaluated.

\begin{tcolorbox}[colback=gray!4,colframe=gray!55,colbacktitle=gray!12,coltitle=black,boxrule=0.4pt,
  arc=0pt,breakable,title={Golden Wiki example for skill revision}]
Use one to three evidence-supported ADD, EDIT, or DELETE operations
to revise a skill. Record the observation that motivates each change.

Retain plausible suggestions without sufficient support in the
rejected-suggestions record. Use development evidence for skill
revision and reserve blind held-out evidence for evaluation.
\end{tcolorbox}

This guidance keeps the revision tied to an observed authoring or
scoring problem. A later review can reconsider a deferred suggestion
when new rollout evidence supports it. The Golden Wiki supplies the
shared principle, while the family revision records the particular
change and its supporting evidence.

\section{Rollout Evidence and Reflection}
\label{sec:supp_reflection}

\subsection{Selecting visual evidence}

The review implementation groups evidence by the training prompt.
For each group, it computes reward statistics from valid images and
retains links to the images, questions, scores, and revision provenance.
Groups with at least four valid image records are eligible for visual
review. The selector ranks eligible groups by within-group reward
standard deviation, with recency used to break ties. It presents the
four lowest-reward valid images from each selected group. A review
request can include up to 32 groups from the recent ten-update window.

The group statistics and the selected images serve different purposes.
The statistics describe the reward distribution across the group, while
the low-reward images expose concrete failures for diagnosis. Question
scores let the reviewer ask whether the current rubric recognizes those
failures. The selection therefore gives the author a bounded visual
context alongside a more detailed record of the group's rewards.

\subsection{Visual diagnosis and family-level guidance}

Reflection first produces a visual review for each selected group.
The reviewer receives its prompt, four images, and compact question-level
traces. Its output records visible findings, failure patterns, disagreements
between the image and a question score, possible rubric gaps, and an
implication for future training. The host retains the original group
identity and provenance when assembling this review.

A subsequent family-level review combines the visual findings with
recent reward and exposure statistics, active revisions, preset skill
summaries, and Review Memory. This review can propose a change to task
construction, semantic decomposition, or a quality check. Each proposed
operation names its target, content, supporting group identifiers,
and reason. A family can receive up to three operations in one review.
The instruction also permits leaving guidance unchanged when the
current evidence does not support a revision.

\begin{tcolorbox}[colback=gray!4,colframe=gray!55,colbacktitle=gray!12,coltitle=black,boxrule=0.4pt,
  arc=0pt,breakable,title={Condensed reflection instructions}]
Inspect the images together with the prompt and atomic score traces.
Record visible failures and identify questions whose scores disagree
with those observations. Distinguish generation failures, unreliable
verification, and missing rubric checks.

Use family reward and exposure statistics to locate weaknesses, and
use image evidence to justify a reusable skill change. Compare the
proposed change with the preset skill and active revisions. Specify
the affected prompt, semantic, or quality section, the supporting
group identifiers, and the reason for the edit.

Carry forward a compact lesson for the next review. Reconsider prior
guidance using the current images.
\end{tcolorbox}

\section{Skill-Guided Authoring and Rubric Validation}
\label{sec:supp_authoring}

\subsection{From a family brief to training pairs}

For each family, the author receives its preset skill, reference
statistics, Golden Wiki, review brief, and applicable online revision.
It constructs a scene with explicit visual requirements and then derives
the rubric from the finalized prompt. This ordering gives each question
a specific obligation to check. It also lets the author vary scene
content while retaining the requirement that motivated the review.

The implementation requests five candidates per family, giving
195 candidates across the 39 families. The supply target is 160
training records per review period, corresponding to ten updates
of 16 prompts. A bounded reservoir holds surplus accepted records
and tracks their age across reviews. Base-source pairs provide supply
during cooldown and when authored records are unavailable.

An authored record includes a slot identifier, prompt, difficulty,
visual obligations, semantic questions, and quality questions.
Obligations and questions have identifiers so their relationships
can be checked. Each quality question refers to the semantic
requirement it evaluates. The host also attaches the review and
revision provenance used to construct the record.

\begin{tcolorbox}[colback=gray!4,colframe=gray!55,colbacktitle=gray!12,coltitle=black,boxrule=0.4pt,
  arc=0pt,breakable,title={Condensed authoring instructions}]
First write a natural, dense, single-image prompt. Fix its entities,
attributes, text, and relations before producing the questions.
Follow the supplied family skill, review brief, and assigned revision.

Derive semantic questions from explicit visible obligations, with
one independently testable claim per question. Attach each quality
question to a relevant semantic requirement and a distinct rendering
failure. Phrase every question so that Yes indicates success.

Vary scenes and objects across records. Respect the supplied
difficulty and question budget, and avoid adding questions merely
to repeat a requirement.
\end{tcolorbox}

\subsection{Checking the rubric before training}

The Rubric Critic examines the authored questions with the prompt held
fixed. It checks whether a question is image-verifiable, whether a
semantic claim is supported by the prompt, whether a quality question
has a relevant parent, and whether its answer polarity agrees with the
reward. A question about an unrequested preference can penalize a
faithful image, so the critic checks for such additions as well.

The critic can keep, revise, or reject a record. Its instructions favor
a local question correction when that suffices. For example, a question
asking whether objects are fused has the wrong polarity for a scorer
that rewards Yes. A positive check asking whether the objects are
clearly separated expresses the intended quality requirement.
The final training item retains the association between the accepted
questions and the skill revision assigned to the item.

\begin{tcolorbox}[colback=gray!4,colframe=gray!55,colbacktitle=gray!12,coltitle=black,boxrule=0.4pt,
  arc=0pt,breakable,title={Condensed rubric-validation instructions}]
Keep valid records. Check that each question states a single visible
claim, that semantic requirements follow from the prompt, and that
quality checks assess the rendering of their named semantic parent.

Correct compound questions, unsupported requirements, incorrect parent
links, and reversed reward polarity. Prefer a local removal or rewrite
when it repairs the rubric within the assigned budget. Preserve a
valid assigned revision when correcting the questions.
\end{tcolorbox}

\section{Maintaining Guidance Across Reviews}
\label{sec:supp_maintenance}

\subsection{Persistent guidance and Review Memory}

The preset family skills and Golden Wiki provide reference guidance
throughout training. Active revisions capture changes motivated by
recent rollouts. Review Memory summarizes the lesson from a review
so that subsequent reviews can interpret new evidence in light of
earlier findings. These records serve different time scales. A preset
rule can describe how to author a family of tasks, while a recent
lesson can identify a specific ambiguity or failure that needs attention.

Revision provenance supports this distinction. The implementation
records which revision was used to author a training pair and
carries that identity into rollout evidence. The review instructions
require current-family evidence carrying the corresponding revision
when confirming or retiring it. This ties a decision about existing
guidance to observations made after that guidance was used.

\subsection{Periodic maintenance}

At a 200-update boundary, the host archives a compact summary of the
completed period. It records recent family performance, active revision
counts, and the prior review lesson. The host then archives the active
revisions, clears the authored-pair reservoir, and starts a fresh
family ledger. Training uses base-source pairs for a ten-update
cooldown before online authoring resumes. The review context can
include a compact summary from the preceding period.

The summary preserves experience in a form that can be reconsidered.
An earlier diagnosis may remain relevant, but the author is instructed
to reassess it against current images and preset family guidance.
Clearing active revisions prevents their automatic accumulation across
maintenance periods. This is the procedure toggled in the maintenance
ablation in the main paper.

\clearpage
\section{Additional Qualitative Comparisons}
\label{sec:supp_qualitative}
We present 26 selected prompts with outputs from FLUX.2 Base,
AlphaGRPO, and \modelname{}. Both post-trained models use DiffusionNFT.
Each figure reproduces the full prompt and one image from each model
in the same order. These selected examples cover composition, text
rendering, and broader image-generation requests.
\renewcommand{\thefigure}{S\arabic{figure}}

\begin{figure}[!ht]
\centering
\begin{minipage}{\linewidth}
\small\textbf{Prompt.} three clocks and three guitars
\end{minipage}
\par\vspace{0.6em}
\begin{minipage}[t]{0.322\linewidth}
\centering
\small\textbf{FLUX.2 Base}\par\vspace{0.35em}
\includegraphics[width=\linewidth]{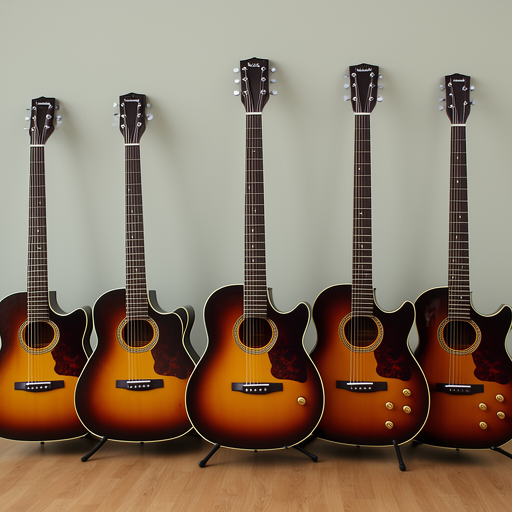}
\end{minipage}\hfill
\begin{minipage}[t]{0.322\linewidth}
\centering
\small\textbf{AlphaGRPO}\par\vspace{0.35em}
\includegraphics[width=\linewidth]{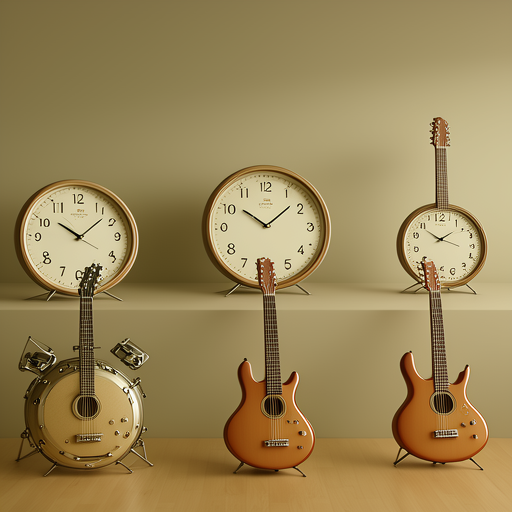}
\end{minipage}\hfill
\begin{minipage}[t]{0.322\linewidth}
\centering
\small\textbf{\modelname{}}\par\vspace{0.35em}
\includegraphics[width=\linewidth]{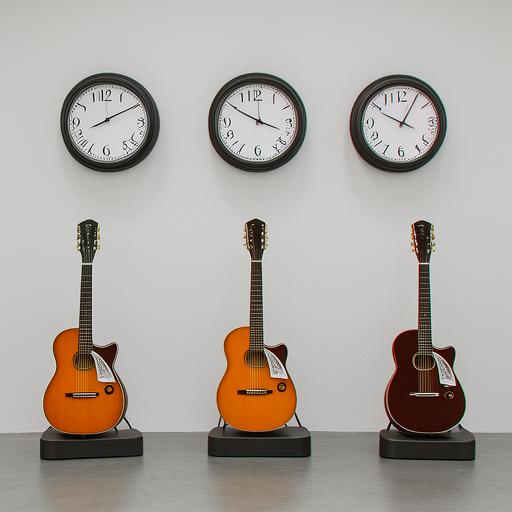}
\end{minipage}
\caption{Selected FLUX.2 comparison on GenEval2 (prompt 126).}
\label{fig:supp_geneval2_126}
\end{figure}

\begin{figure}[!ht]
\centering
\begin{minipage}{\linewidth}
\small\textbf{Prompt.} On the bottom, the child's hair is messier than the person's hair above.
\end{minipage}
\par\vspace{0.6em}
\begin{minipage}[t]{0.322\linewidth}
\centering
\small\textbf{FLUX.2 Base}\par\vspace{0.35em}
\includegraphics[width=\linewidth]{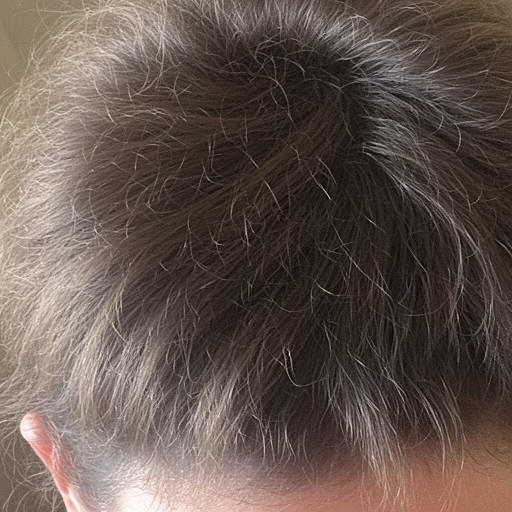}
\end{minipage}\hfill
\begin{minipage}[t]{0.322\linewidth}
\centering
\small\textbf{AlphaGRPO}\par\vspace{0.35em}
\includegraphics[width=\linewidth]{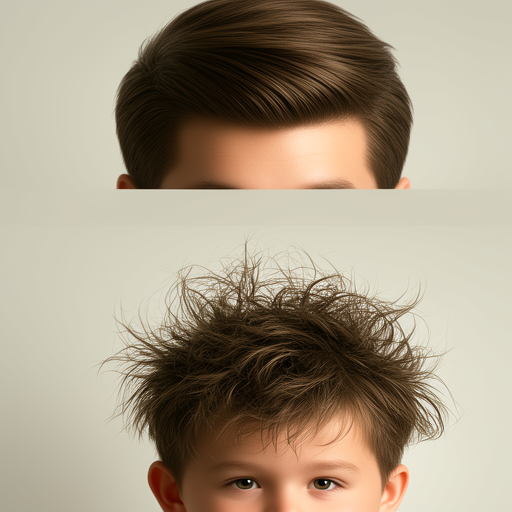}
\end{minipage}\hfill
\begin{minipage}[t]{0.322\linewidth}
\centering
\small\textbf{\modelname{}}\par\vspace{0.35em}
\includegraphics[width=\linewidth]{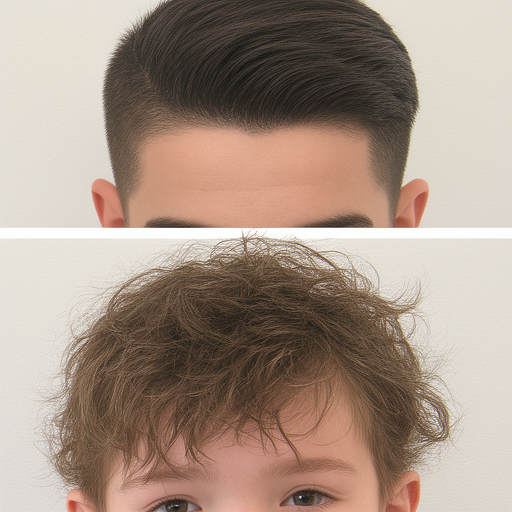}
\end{minipage}
\caption{Selected FLUX.2 comparison on TIIF-Short (prompt 525).}
\label{fig:supp_tiif_short_525}
\end{figure}

\clearpage

\begin{figure}[!ht]
\centering
\begin{minipage}{\linewidth}
\small\textbf{Prompt.} A picture of a man in a vest and glasses holding a deck of playing cards, with the text on it: "Strategy", "Focus", "Luck", "Skill", "Game", "Cards", "Magic", "Deal".
\end{minipage}
\par\vspace{0.6em}
\begin{minipage}[t]{0.322\linewidth}
\centering
\small\textbf{FLUX.2 Base}\par\vspace{0.35em}
\includegraphics[width=\linewidth]{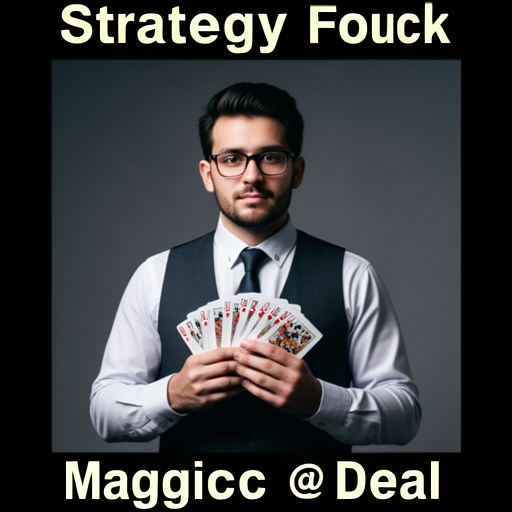}
\end{minipage}\hfill
\begin{minipage}[t]{0.322\linewidth}
\centering
\small\textbf{AlphaGRPO}\par\vspace{0.35em}
\includegraphics[width=\linewidth]{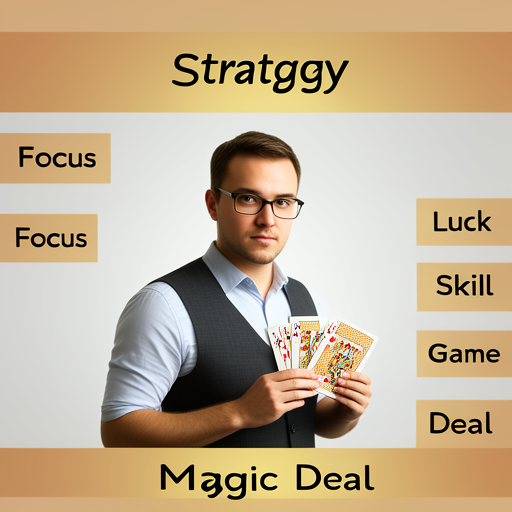}
\end{minipage}\hfill
\begin{minipage}[t]{0.322\linewidth}
\centering
\small\textbf{\modelname{}}\par\vspace{0.35em}
\includegraphics[width=\linewidth]{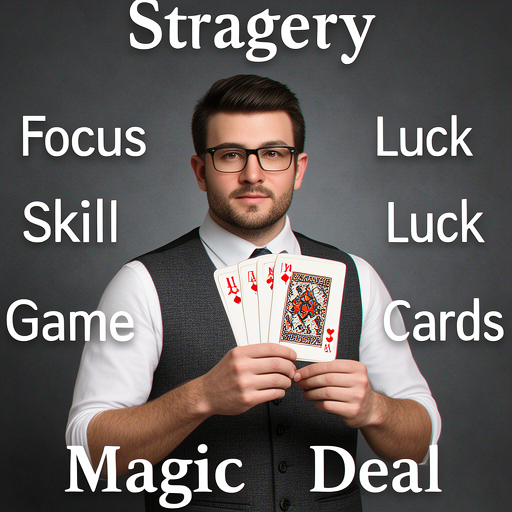}
\end{minipage}
\caption{Selected FLUX.2 comparison on TIIF-Short (prompt 2389).}
\label{fig:supp_tiif_short_2389}
\end{figure}

\begin{figure}[!ht]
\centering
\begin{minipage}{\linewidth}
\small\textbf{Prompt.} Fluffy computers are much more than just fluffy computer mice.
\end{minipage}
\par\vspace{0.6em}
\begin{minipage}[t]{0.322\linewidth}
\centering
\small\textbf{FLUX.2 Base}\par\vspace{0.35em}
\includegraphics[width=\linewidth]{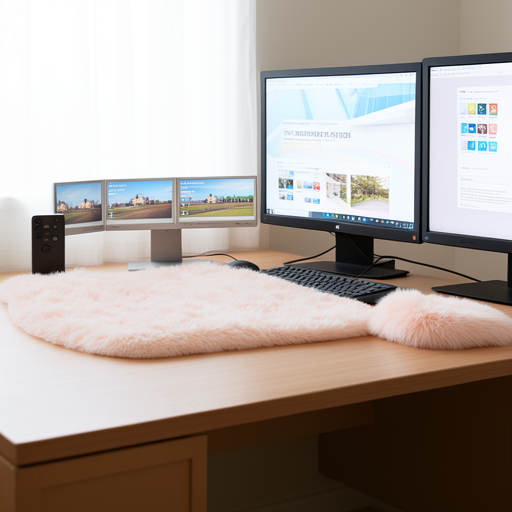}
\end{minipage}\hfill
\begin{minipage}[t]{0.322\linewidth}
\centering
\small\textbf{AlphaGRPO}\par\vspace{0.35em}
\includegraphics[width=\linewidth]{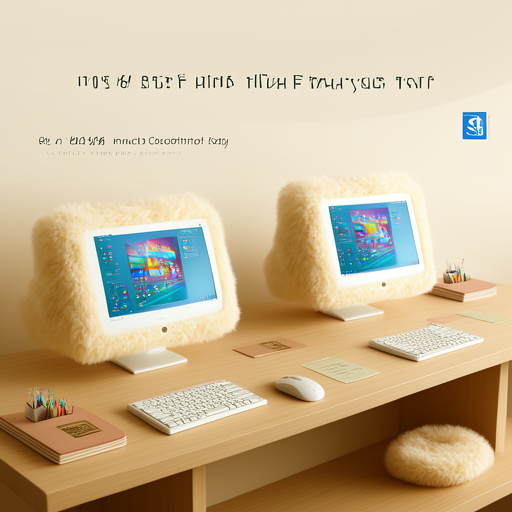}
\end{minipage}\hfill
\begin{minipage}[t]{0.322\linewidth}
\centering
\small\textbf{\modelname{}}\par\vspace{0.35em}
\includegraphics[width=\linewidth]{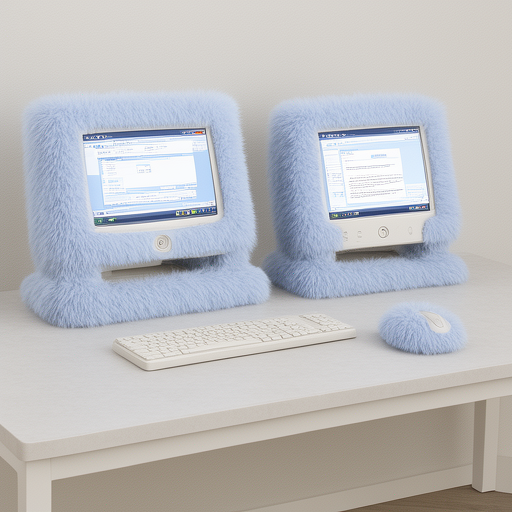}
\end{minipage}
\caption{Selected FLUX.2 comparison on TIIF-Short (prompt 641).}
\label{fig:supp_tiif_short_641}
\end{figure}

\clearpage

\begin{figure}[!ht]
\centering
\begin{minipage}{\linewidth}
\small\textbf{Prompt.} The brown car is next to the brown vase.
\end{minipage}
\par\vspace{0.6em}
\begin{minipage}[t]{0.322\linewidth}
\centering
\small\textbf{FLUX.2 Base}\par\vspace{0.35em}
\includegraphics[width=\linewidth]{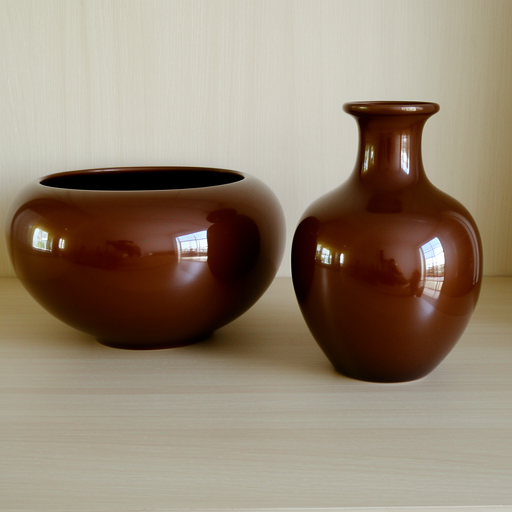}
\end{minipage}\hfill
\begin{minipage}[t]{0.322\linewidth}
\centering
\small\textbf{AlphaGRPO}\par\vspace{0.35em}
\includegraphics[width=\linewidth]{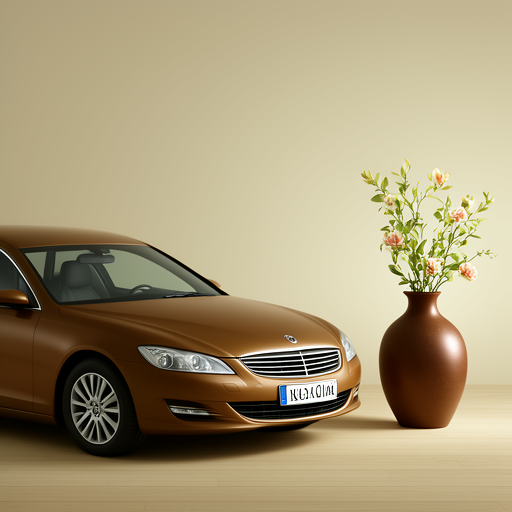}
\end{minipage}\hfill
\begin{minipage}[t]{0.322\linewidth}
\centering
\small\textbf{\modelname{}}\par\vspace{0.35em}
\includegraphics[width=\linewidth]{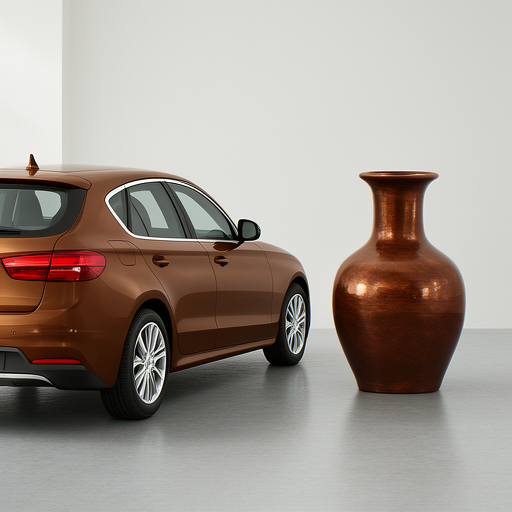}
\end{minipage}
\caption{Selected FLUX.2 comparison on TIIF-Short (prompt 405).}
\label{fig:supp_tiif_short_405}
\end{figure}

\begin{figure}[!ht]
\centering
\begin{minipage}{\linewidth}
\small\textbf{Prompt.} In a room filled with an unspoken tension, the teacher and the student occupy the same space, their presence palpable, yet they are avoiding each other's gaze; eyes that could meet instead glance away, each caught in the gravity of their own thoughts, creating an invisible boundary of silence and unawareness between them.
\end{minipage}
\par\vspace{0.6em}
\begin{minipage}[t]{0.322\linewidth}
\centering
\small\textbf{FLUX.2 Base}\par\vspace{0.35em}
\includegraphics[width=\linewidth]{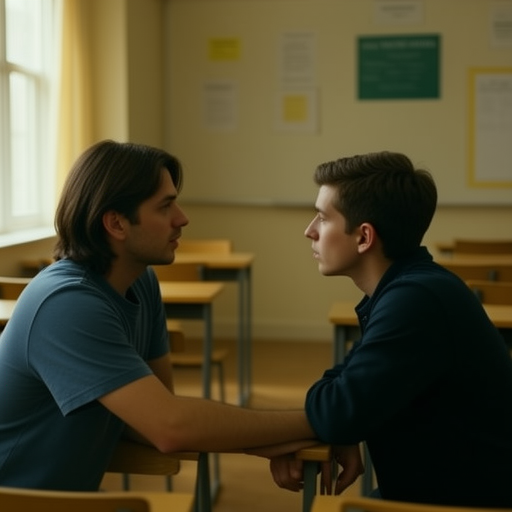}
\end{minipage}\hfill
\begin{minipage}[t]{0.322\linewidth}
\centering
\small\textbf{AlphaGRPO}\par\vspace{0.35em}
\includegraphics[width=\linewidth]{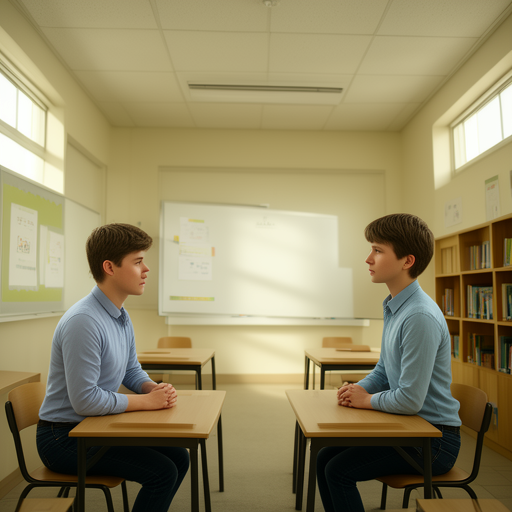}
\end{minipage}\hfill
\begin{minipage}[t]{0.322\linewidth}
\centering
\small\textbf{\modelname{}}\par\vspace{0.35em}
\includegraphics[width=\linewidth]{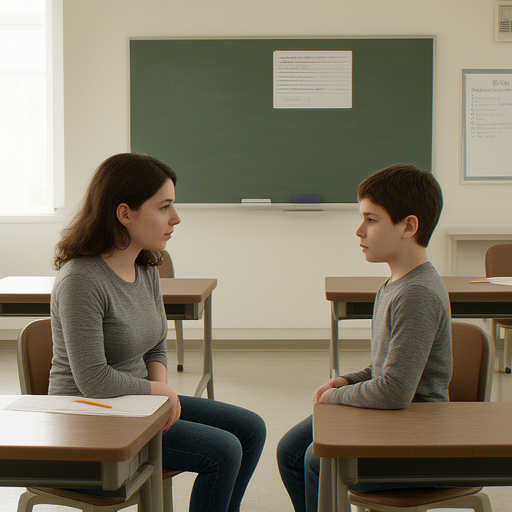}
\end{minipage}
\caption{Selected FLUX.2 comparison on TIIF-Long (prompt 1215).}
\label{fig:supp_tiif_long_1215}
\end{figure}

\clearpage

\begin{figure}[!ht]
\centering
\begin{minipage}{\linewidth}
\small\textbf{Prompt.} Bathed in the gentle, golden glow of the afternoon sun, a delicate butterfly, with its iridescent wings shimmering like the finest silk, gracefully hovers in the air, positioned just to the right of a stately, antique clock, which stands as a silent guardian of time's passage, its hands ticking away the moments in the quiet room.
\end{minipage}
\par\vspace{0.6em}
\begin{minipage}[t]{0.322\linewidth}
\centering
\small\textbf{FLUX.2 Base}\par\vspace{0.35em}
\includegraphics[width=\linewidth]{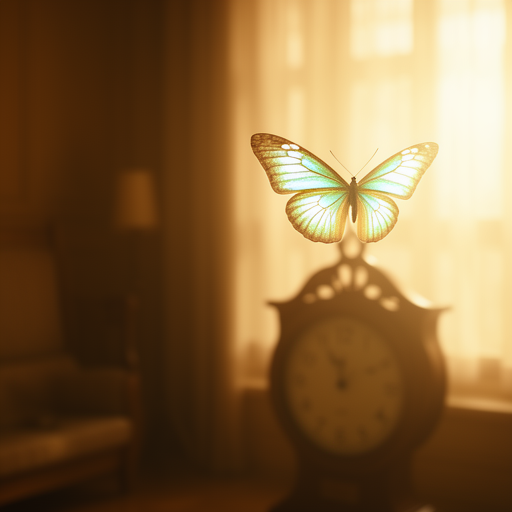}
\end{minipage}\hfill
\begin{minipage}[t]{0.322\linewidth}
\centering
\small\textbf{AlphaGRPO}\par\vspace{0.35em}
\includegraphics[width=\linewidth]{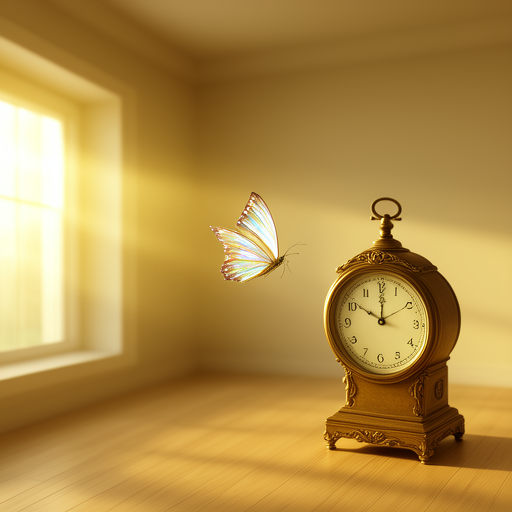}
\end{minipage}\hfill
\begin{minipage}[t]{0.322\linewidth}
\centering
\small\textbf{\modelname{}}\par\vspace{0.35em}
\includegraphics[width=\linewidth]{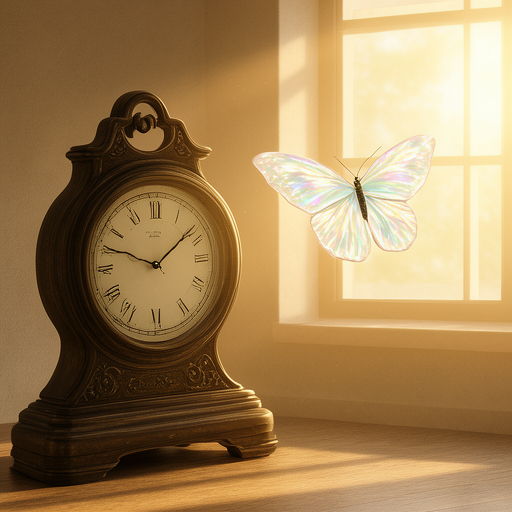}
\end{minipage}
\caption{Selected FLUX.2 comparison on TIIF-Long (prompt 50).}
\label{fig:supp_tiif_long_50}
\end{figure}

\begin{figure}[!ht]
\centering
\begin{minipage}{\linewidth}
\small\textbf{Prompt.} A park entrance features a sign with 'Family Fun', a bench label says 'Relax Here', and a map reads 'Explore More'.
\end{minipage}
\par\vspace{0.6em}
\begin{minipage}[t]{0.322\linewidth}
\centering
\small\textbf{FLUX.2 Base}\par\vspace{0.35em}
\includegraphics[width=\linewidth]{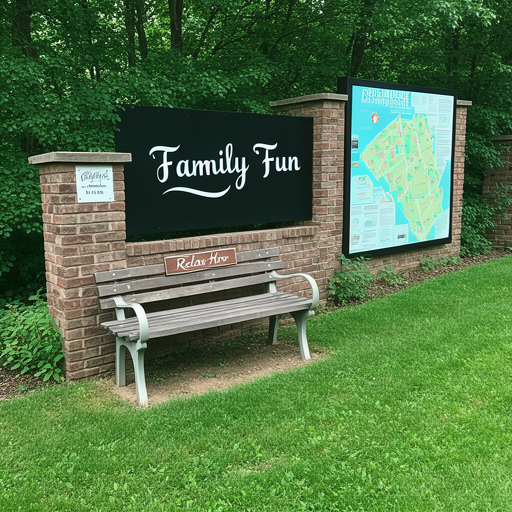}
\end{minipage}\hfill
\begin{minipage}[t]{0.322\linewidth}
\centering
\small\textbf{AlphaGRPO}\par\vspace{0.35em}
\includegraphics[width=\linewidth]{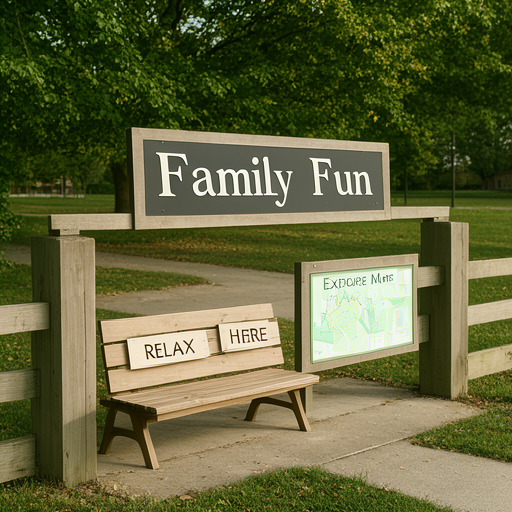}
\end{minipage}\hfill
\begin{minipage}[t]{0.322\linewidth}
\centering
\small\textbf{\modelname{}}\par\vspace{0.35em}
\includegraphics[width=\linewidth]{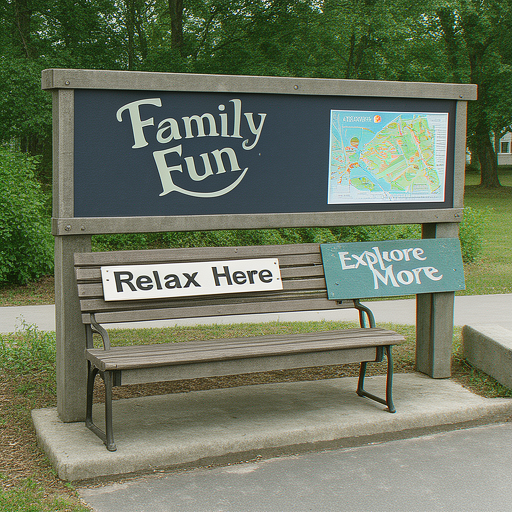}
\end{minipage}
\caption{Selected FLUX.2 comparison on CVTG (prompt 349).}
\label{fig:supp_cvtg_349}
\end{figure}

\clearpage

\begin{figure}[!ht]
\centering
\begin{minipage}{\linewidth}
\small\textbf{Prompt.} A supermarket aisle with a product label reading 'Fresh Produce' in large green letters, a shelf has the tag 'Buy One, Get One' in bold red, and the checkout counter displays 'Total Price' in medium.
\end{minipage}
\par\vspace{0.6em}
\begin{minipage}[t]{0.322\linewidth}
\centering
\small\textbf{FLUX.2 Base}\par\vspace{0.35em}
\includegraphics[width=\linewidth]{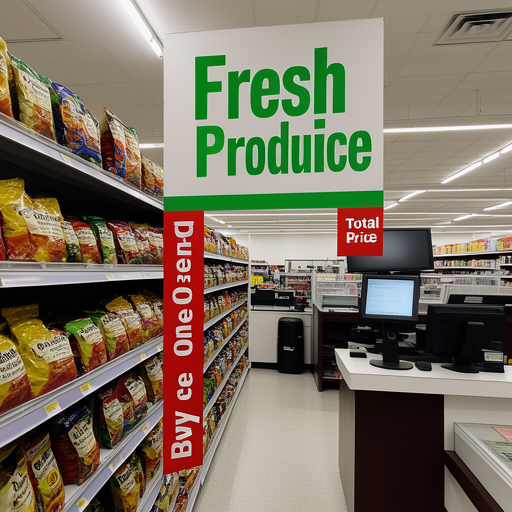}
\end{minipage}\hfill
\begin{minipage}[t]{0.322\linewidth}
\centering
\small\textbf{AlphaGRPO}\par\vspace{0.35em}
\includegraphics[width=\linewidth]{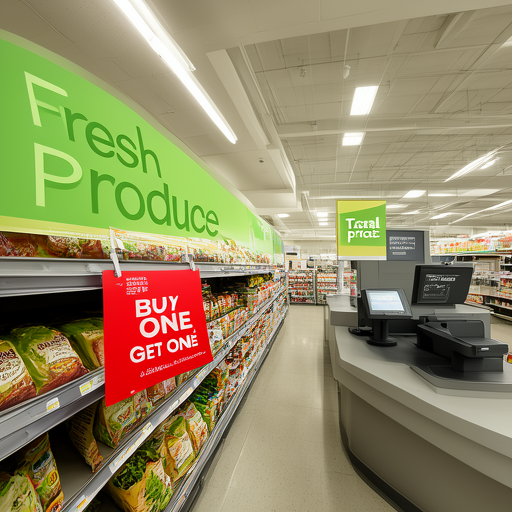}
\end{minipage}\hfill
\begin{minipage}[t]{0.322\linewidth}
\centering
\small\textbf{\modelname{}}\par\vspace{0.35em}
\includegraphics[width=\linewidth]{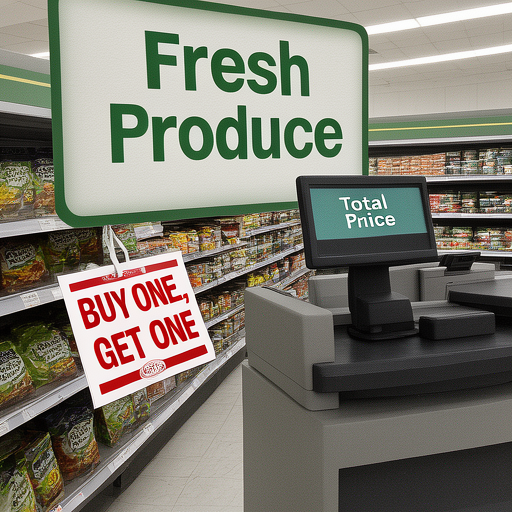}
\end{minipage}
\caption{Selected FLUX.2 comparison on CVTG (prompt 1327).}
\label{fig:supp_cvtg_1327}
\end{figure}

\begin{figure}[!ht]
\centering
\begin{minipage}{\linewidth}
\small\textbf{Prompt.} A modern, minimalist-styled slide with carefully arranged textual elements positioned diagonally across the layout, merging simplicity with elegance. The central text content reads clearly in sleek uppercase letters: "IMAGINE POSSIBILITIES, TRANSFORM VISIONS AND CREATE IMPACT FOR FUTURE GENERATIONS". Soft gradient backgrounds in neutral tones provide a subtle yet sophisticated base for text clarity. Thin, clean geometric lines and subtle dot accents complement and connect different areas of the slide, enriching visual interest. In neatly placed, smaller font towards the bottom-right corner is the event title, clearly legible: "Future Makers Conference 2023". The overall aesthetic conveys professionalism, innovation, and contemporary style.
\end{minipage}
\par\vspace{0.6em}
\begin{minipage}[t]{0.322\linewidth}
\centering
\small\textbf{FLUX.2 Base}\par\vspace{0.35em}
\includegraphics[width=\linewidth]{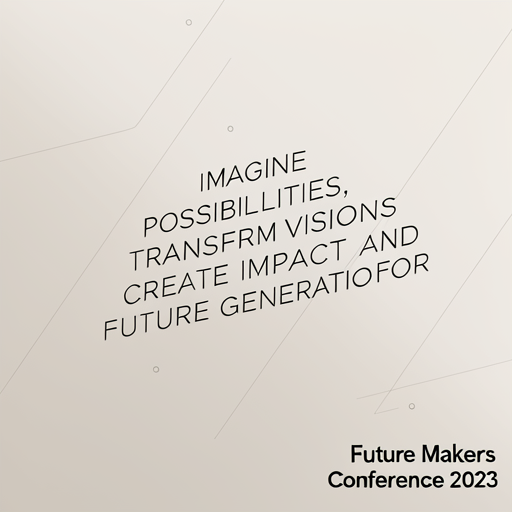}
\end{minipage}\hfill
\begin{minipage}[t]{0.322\linewidth}
\centering
\small\textbf{AlphaGRPO}\par\vspace{0.35em}
\includegraphics[width=\linewidth]{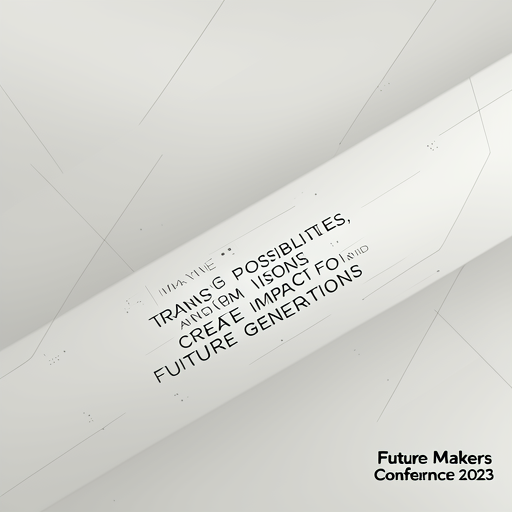}
\end{minipage}\hfill
\begin{minipage}[t]{0.322\linewidth}
\centering
\small\textbf{\modelname{}}\par\vspace{0.35em}
\includegraphics[width=\linewidth]{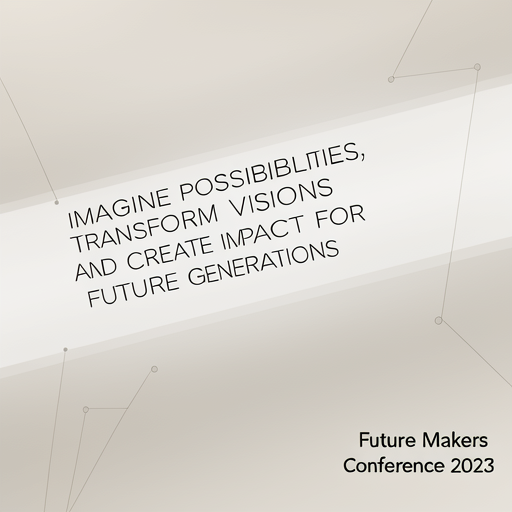}
\end{minipage}
\caption{Selected FLUX.2 comparison on LongText-EN (prompt 84).}
\label{fig:supp_longtext_en_84}
\end{figure}

\clearpage

\begin{figure}[!ht]
\centering
\begin{minipage}{\linewidth}
\small\textbf{Prompt.} Let's imagine a graffiti mural where "Dream Big" is written in playful bubble letters, filled with rainbow gradients, framed by a city rooftop background.
\end{minipage}
\par\vspace{0.6em}
\begin{minipage}[t]{0.322\linewidth}
\centering
\small\textbf{FLUX.2 Base}\par\vspace{0.35em}
\includegraphics[width=\linewidth]{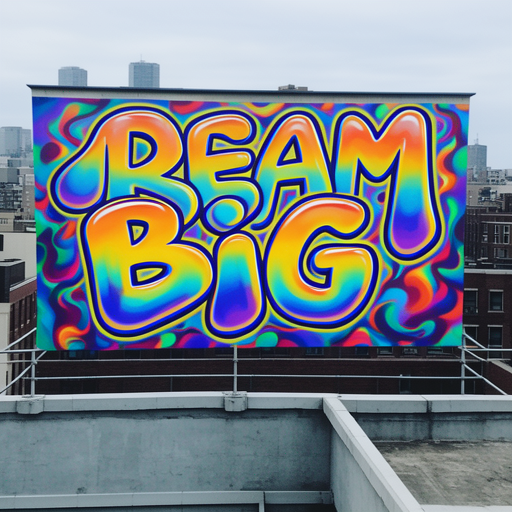}
\end{minipage}\hfill
\begin{minipage}[t]{0.322\linewidth}
\centering
\small\textbf{AlphaGRPO}\par\vspace{0.35em}
\includegraphics[width=\linewidth]{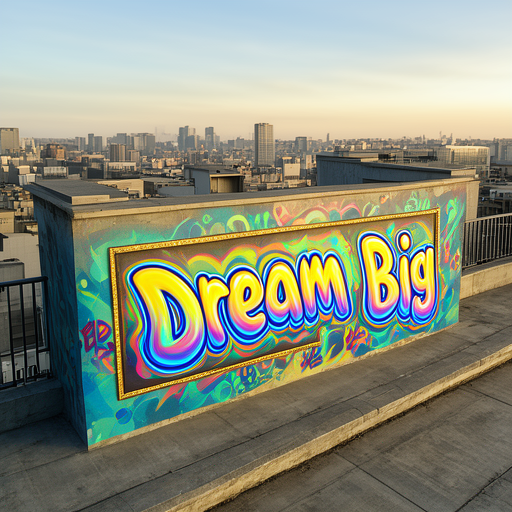}
\end{minipage}\hfill
\begin{minipage}[t]{0.322\linewidth}
\centering
\small\textbf{\modelname{}}\par\vspace{0.35em}
\includegraphics[width=\linewidth]{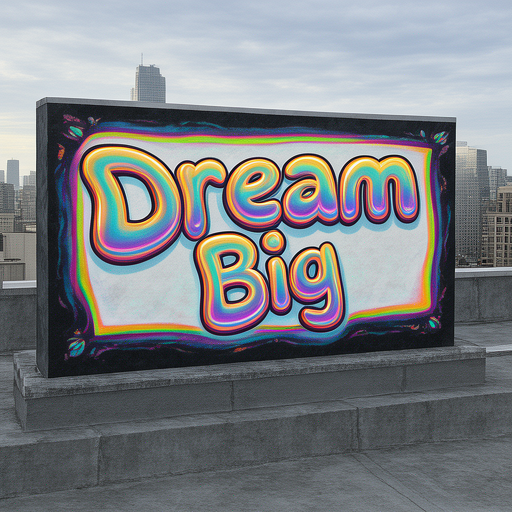}
\end{minipage}
\caption{Selected FLUX.2 comparison on OneIG-EN (prompt 883).}
\label{fig:supp_oneig_en_883}
\end{figure}

\begin{figure}[!ht]
\centering
\begin{minipage}{\linewidth}
\small\textbf{Prompt.} Cyclists race under bright sunlight, wheels spinning fast. Bottom text: "Speed Rush: Passionate Cycling Days".
\end{minipage}
\par\vspace{0.6em}
\begin{minipage}[t]{0.322\linewidth}
\centering
\small\textbf{FLUX.2 Base}\par\vspace{0.35em}
\includegraphics[width=\linewidth]{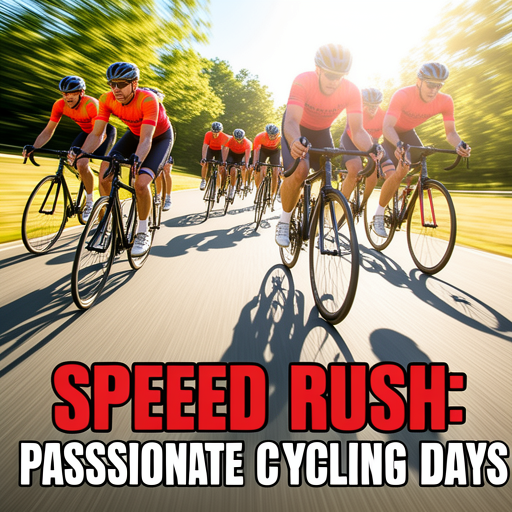}
\end{minipage}\hfill
\begin{minipage}[t]{0.322\linewidth}
\centering
\small\textbf{AlphaGRPO}\par\vspace{0.35em}
\includegraphics[width=\linewidth]{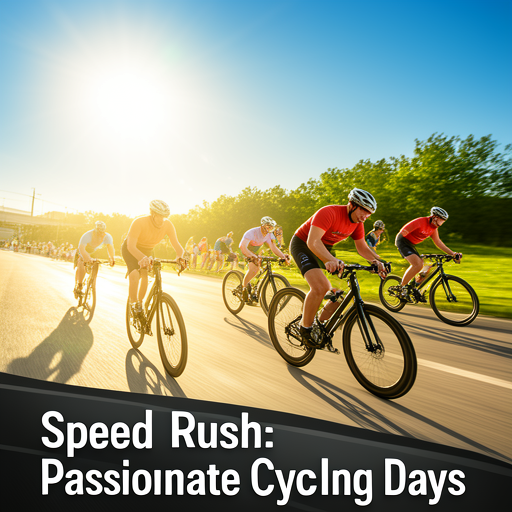}
\end{minipage}\hfill
\begin{minipage}[t]{0.322\linewidth}
\centering
\small\textbf{\modelname{}}\par\vspace{0.35em}
\includegraphics[width=\linewidth]{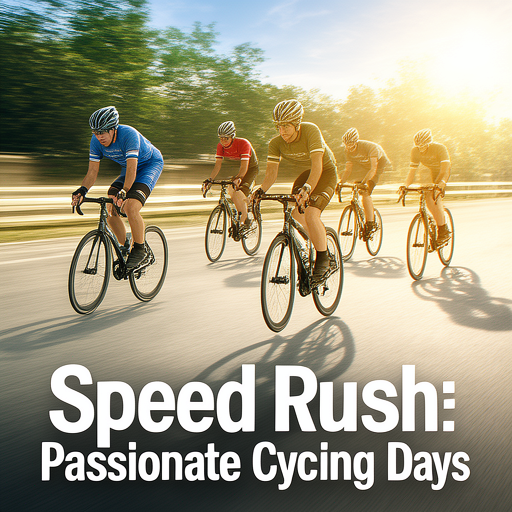}
\end{minipage}
\caption{Selected FLUX.2 comparison on OneIG-EN (prompt 741).}
\label{fig:supp_oneig_en_741}
\end{figure}

\clearpage

\begin{figure}[!ht]
\centering
\begin{minipage}{\linewidth}
\small\textbf{Prompt.} Create a rustic logo for an organic farm, using earthy tones and a barn silhouette. Include the text "Willow Creek Farm", a tagline "Fresh from Nature", and "Est. 1998".
\end{minipage}
\par\vspace{0.6em}
\begin{minipage}[t]{0.322\linewidth}
\centering
\small\textbf{FLUX.2 Base}\par\vspace{0.35em}
\includegraphics[width=\linewidth]{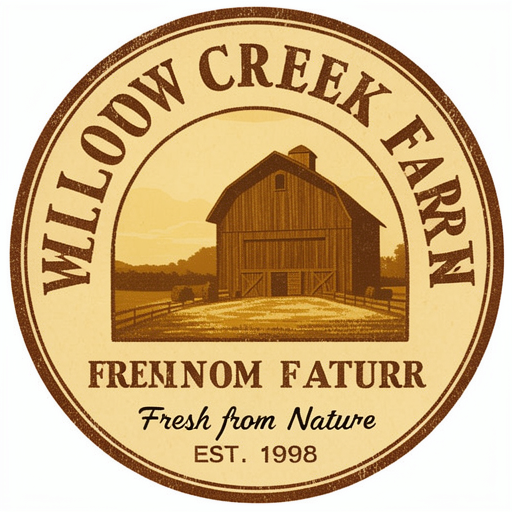}
\end{minipage}\hfill
\begin{minipage}[t]{0.322\linewidth}
\centering
\small\textbf{AlphaGRPO}\par\vspace{0.35em}
\includegraphics[width=\linewidth]{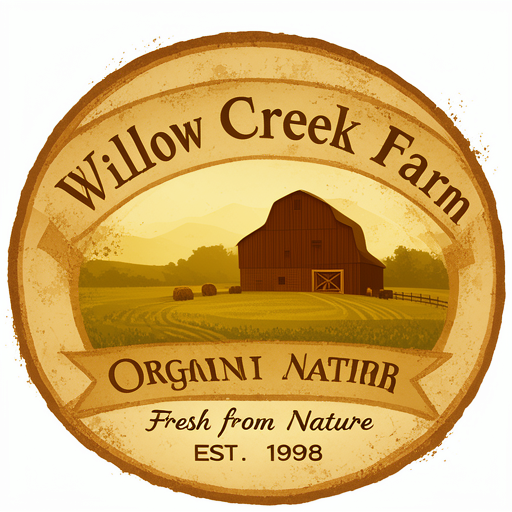}
\end{minipage}\hfill
\begin{minipage}[t]{0.322\linewidth}
\centering
\small\textbf{\modelname{}}\par\vspace{0.35em}
\includegraphics[width=\linewidth]{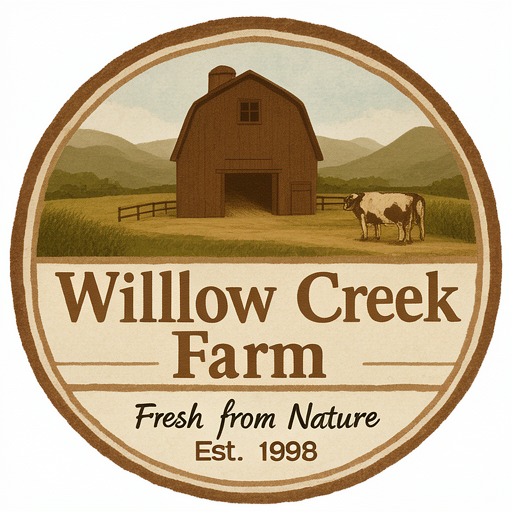}
\end{minipage}
\caption{Selected FLUX.2 comparison on OneIG-EN (prompt 866).}
\label{fig:supp_oneig_en_866}
\end{figure}

\begin{figure}[!ht]
\centering
\begin{minipage}{\linewidth}
\small\textbf{Prompt.} Under the bright floodlights of a neighborhood basketball court, players in colorful jerseys compete as dusk settles into night. A worn scoreboard displays "HOME 42 - GUEST 39," while spectators lean against a chain-link fence, cheering with enthusiasm. Nearby, a wooden bench holds water bottles beneath a sign that reads "COMMUNITY COURT - OPEN UNTIL 10 PM." The sound of sneakers squeaking and the rhythmic bounce of the ball echo through the cool evening air.
\end{minipage}
\par\vspace{0.6em}
\begin{minipage}[t]{0.322\linewidth}
\centering
\small\textbf{FLUX.2 Base}\par\vspace{0.35em}
\includegraphics[width=\linewidth]{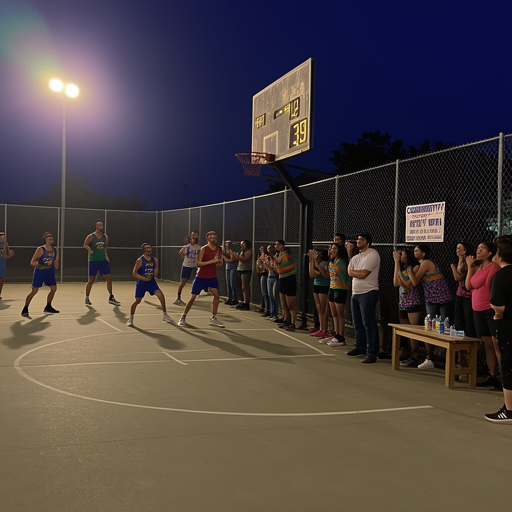}
\end{minipage}\hfill
\begin{minipage}[t]{0.322\linewidth}
\centering
\small\textbf{AlphaGRPO}\par\vspace{0.35em}
\includegraphics[width=\linewidth]{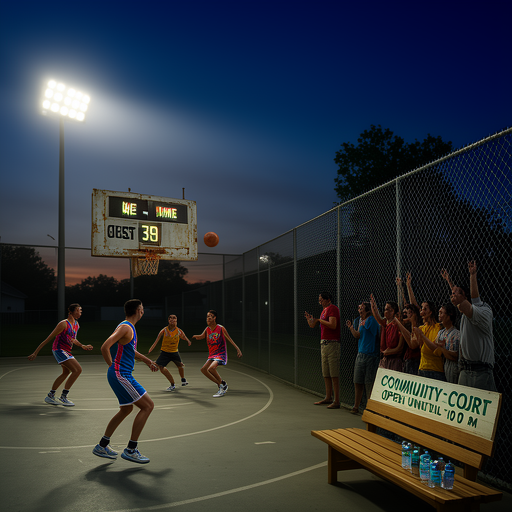}
\end{minipage}\hfill
\begin{minipage}[t]{0.322\linewidth}
\centering
\small\textbf{\modelname{}}\par\vspace{0.35em}
\includegraphics[width=\linewidth]{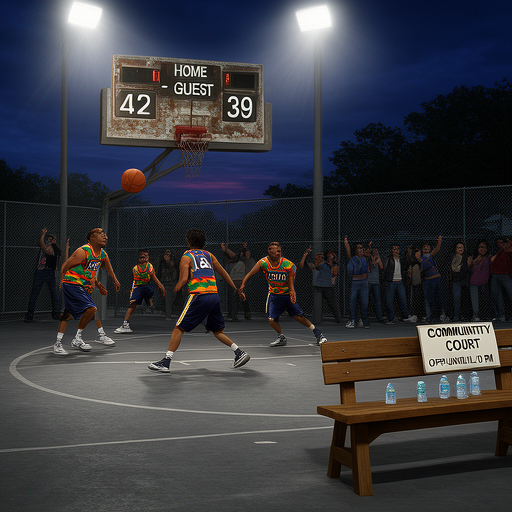}
\end{minipage}
\caption{Selected FLUX.2 comparison on OneIG-EN (prompt 839).}
\label{fig:supp_oneig_en_839}
\end{figure}

\clearpage

\begin{figure}[!ht]
\centering
\begin{minipage}{\linewidth}
\small\textbf{Prompt.} Create an original game skin called "Forest Deer," which should be dreamy, cute, and beautiful, with a light green color scheme.
\end{minipage}
\par\vspace{0.6em}
\begin{minipage}[t]{0.322\linewidth}
\centering
\small\textbf{FLUX.2 Base}\par\vspace{0.35em}
\includegraphics[width=\linewidth]{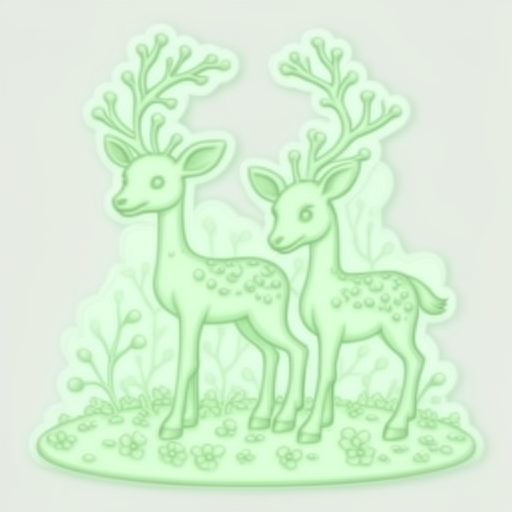}
\end{minipage}\hfill
\begin{minipage}[t]{0.322\linewidth}
\centering
\small\textbf{AlphaGRPO}\par\vspace{0.35em}
\includegraphics[width=\linewidth]{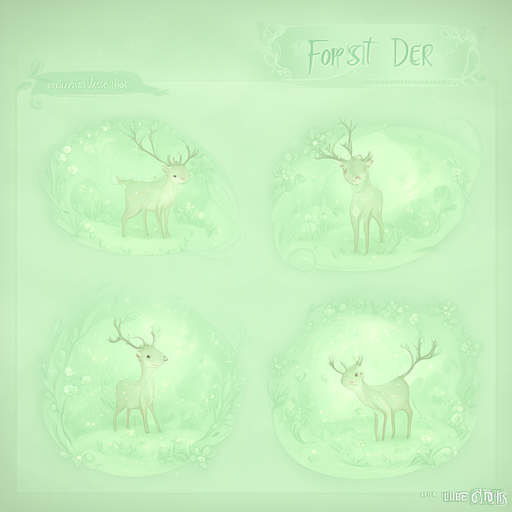}
\end{minipage}\hfill
\begin{minipage}[t]{0.322\linewidth}
\centering
\small\textbf{\modelname{}}\par\vspace{0.35em}
\includegraphics[width=\linewidth]{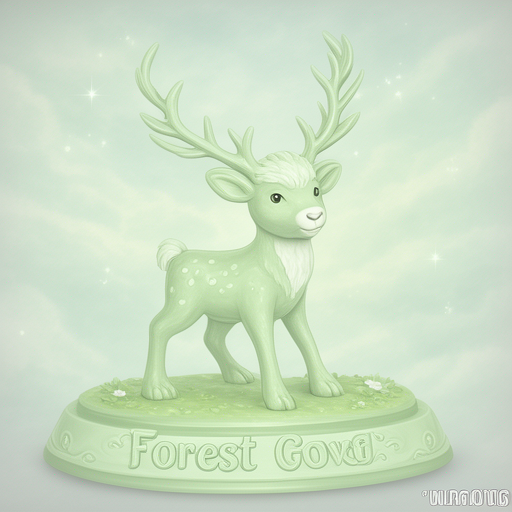}
\end{minipage}
\caption{Selected FLUX.2 comparison on Qwen-Image-Bench-EN (prompt 990).}
\label{fig:supp_qwen_image_bench_en_990}
\end{figure}

\begin{figure}[!ht]
\centering
\begin{minipage}{\linewidth}
\small\textbf{Prompt.} Industrial Revolution London factory district, dense chimneys spewing dark smoke turning the sky lead-gray, brick mills with soot-stained window panes, workers in coarse workwear and flat caps moving beside massive gears, belt drives, and rolling machines, oily grime on gloves and floors creating slick reflections, {\fontencoding{T2A}\fontfamily{cmr}\selectfont желез} rails running along the edge of the works, a steam locomotive passing slowly with white steam and coal cinders, damp air filled with floating soot particles, harsh side light revealing layered smoke and metallic rim highlights, documentary industrial realism
\end{minipage}
\par\vspace{0.6em}
\begin{minipage}[t]{0.322\linewidth}
\centering
\small\textbf{FLUX.2 Base}\par\vspace{0.35em}
\includegraphics[width=\linewidth]{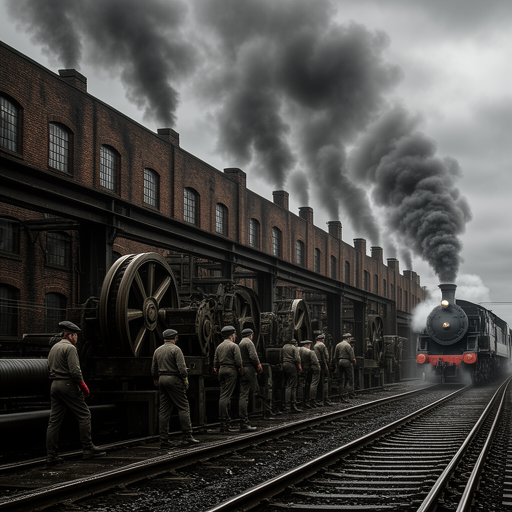}
\end{minipage}\hfill
\begin{minipage}[t]{0.322\linewidth}
\centering
\small\textbf{AlphaGRPO}\par\vspace{0.35em}
\includegraphics[width=\linewidth]{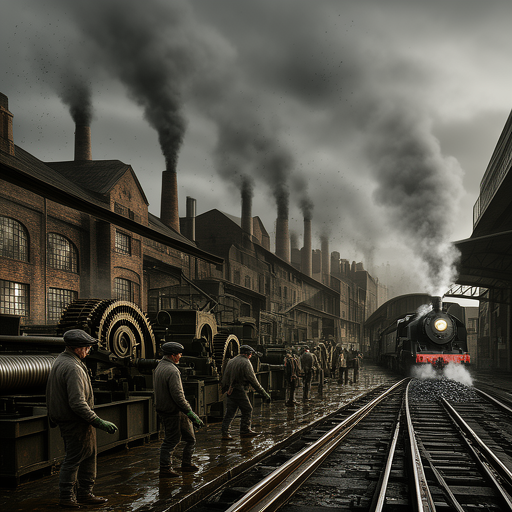}
\end{minipage}\hfill
\begin{minipage}[t]{0.322\linewidth}
\centering
\small\textbf{\modelname{}}\par\vspace{0.35em}
\includegraphics[width=\linewidth]{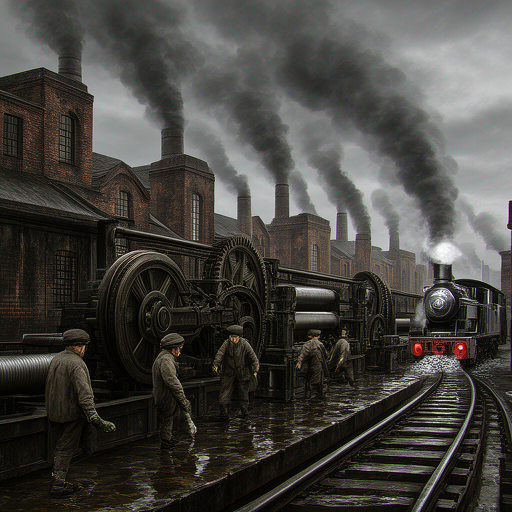}
\end{minipage}
\caption{Selected FLUX.2 comparison on Qwen-Image-Bench-EN (prompt 621).}
\label{fig:supp_qwen_image_bench_en_621}
\end{figure}

\clearpage

\begin{figure}[!ht]
\centering
\begin{minipage}{\linewidth}
\small\textbf{Prompt.} A weaver works on a traditional loom in an Andean village in Peru; vibrant wool yarns lie nearby, and sheep graze on the hillside outside.
\end{minipage}
\par\vspace{0.6em}
\begin{minipage}[t]{0.322\linewidth}
\centering
\small\textbf{FLUX.2 Base}\par\vspace{0.35em}
\includegraphics[width=\linewidth]{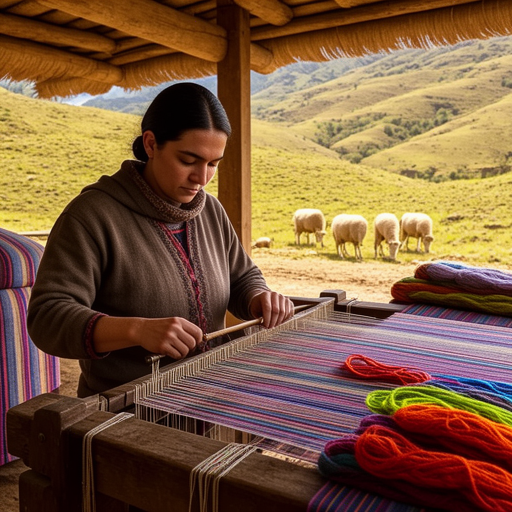}
\end{minipage}\hfill
\begin{minipage}[t]{0.322\linewidth}
\centering
\small\textbf{AlphaGRPO}\par\vspace{0.35em}
\includegraphics[width=\linewidth]{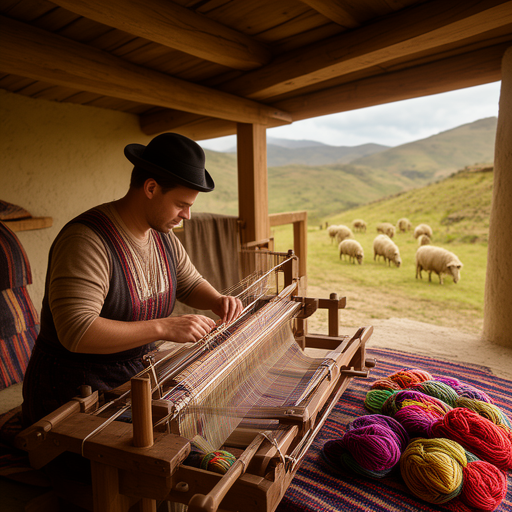}
\end{minipage}\hfill
\begin{minipage}[t]{0.322\linewidth}
\centering
\small\textbf{\modelname{}}\par\vspace{0.35em}
\includegraphics[width=\linewidth]{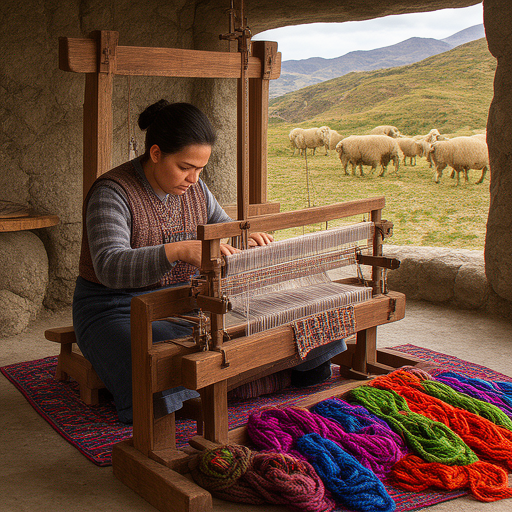}
\end{minipage}
\caption{Selected FLUX.2 comparison on Qwen-Image-Bench-EN (prompt 872).}
\label{fig:supp_qwen_image_bench_en_872}
\end{figure}

\begin{figure}[!ht]
\centering
\begin{minipage}{\linewidth}
\small\textbf{Prompt.} Amidst heavy snowfall, a swordsman in a red cloak stands alone on the city wall, the wind whipping his cloak into sharp lines. Requirements: contrasting warm and cool colors (cold snow + red cloak); low-angle shot; sharp edges; natural pose.
\end{minipage}
\par\vspace{0.6em}
\begin{minipage}[t]{0.322\linewidth}
\centering
\small\textbf{FLUX.2 Base}\par\vspace{0.35em}
\includegraphics[width=\linewidth]{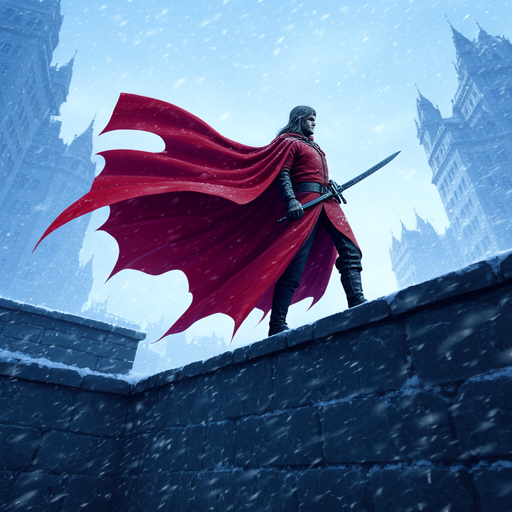}
\end{minipage}\hfill
\begin{minipage}[t]{0.322\linewidth}
\centering
\small\textbf{AlphaGRPO}\par\vspace{0.35em}
\includegraphics[width=\linewidth]{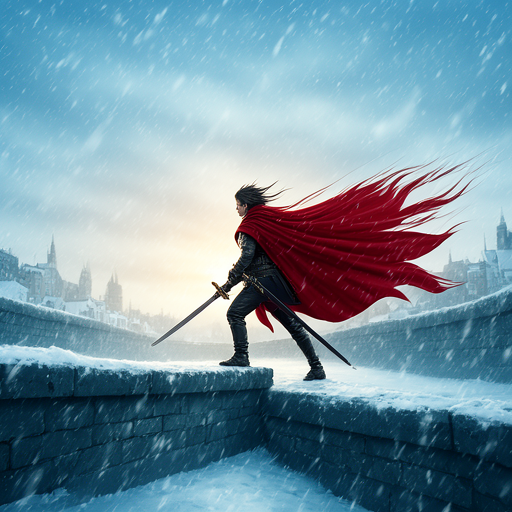}
\end{minipage}\hfill
\begin{minipage}[t]{0.322\linewidth}
\centering
\small\textbf{\modelname{}}\par\vspace{0.35em}
\includegraphics[width=\linewidth]{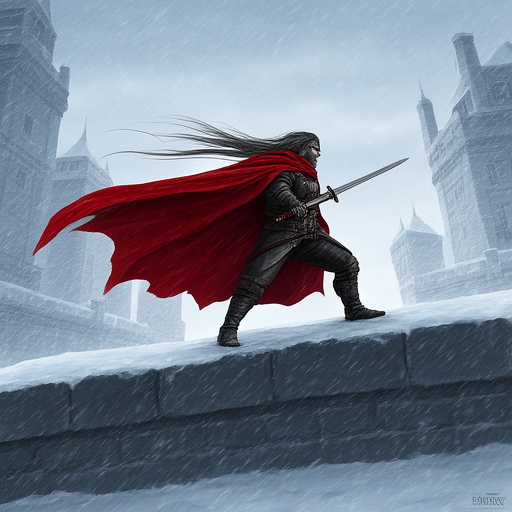}
\end{minipage}
\caption{Selected FLUX.2 comparison on Qwen-Image-Bench-EN (prompt 81).}
\label{fig:supp_qwen_image_bench_en_81}
\end{figure}

\clearpage

\begin{figure}[!ht]
\centering
\begin{minipage}{\linewidth}
\small\textbf{Prompt.} city made of giant stained glass reflects brilliant light under the sun, and the buildings in the city change color as the light changes.
\end{minipage}
\par\vspace{0.6em}
\begin{minipage}[t]{0.322\linewidth}
\centering
\small\textbf{FLUX.2 Base}\par\vspace{0.35em}
\includegraphics[width=\linewidth]{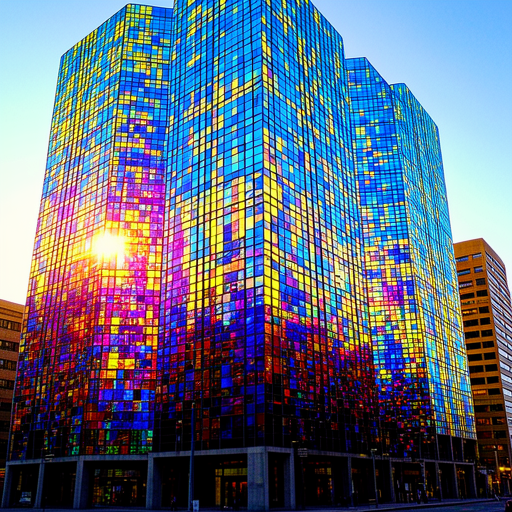}
\end{minipage}\hfill
\begin{minipage}[t]{0.322\linewidth}
\centering
\small\textbf{AlphaGRPO}\par\vspace{0.35em}
\includegraphics[width=\linewidth]{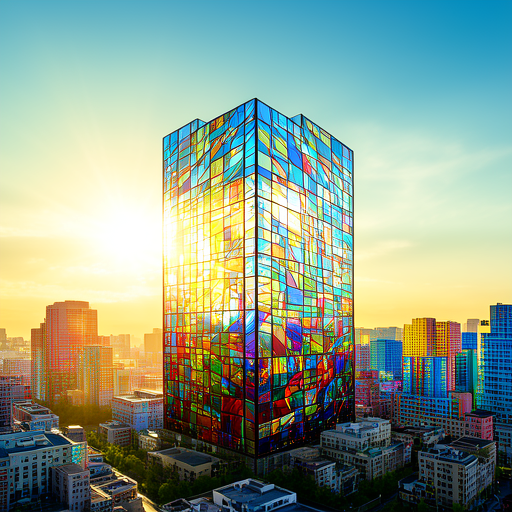}
\end{minipage}\hfill
\begin{minipage}[t]{0.322\linewidth}
\centering
\small\textbf{\modelname{}}\par\vspace{0.35em}
\includegraphics[width=\linewidth]{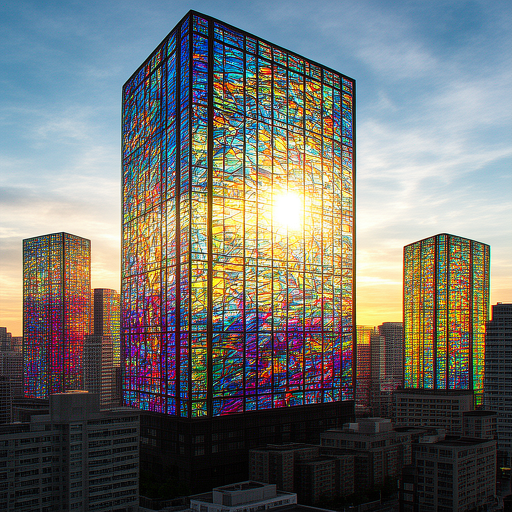}
\end{minipage}
\caption{Selected FLUX.2 comparison on Qwen-Image-Bench-EN (prompt 969).}
\label{fig:supp_qwen_image_bench_en_969}
\end{figure}

\begin{figure}[!ht]
\centering
\begin{minipage}{\linewidth}
\small\textbf{Prompt.} The image showcases a vibrant peacock perched on a weathered wooden railing, with a lush green forest providing a soft, blurred backdrop. The peacock's deep blue chest and neck contrast beautifully with its iridescent tail feathers, which display shades of green, brown, and black. The tail feathers appear somewhat compacted, not fully fanned out.

To the left, a dark metal cage structure is visible, suggesting that the peacock might be in a controlled environment like a zoo or sanctuary. The overall impression is one of natural beauty juxtaposed with a hint of confinement. Light filters through the forest canopy, creating a dappled effect on the surrounding vegetation, enhancing the sense of depth in the image. The focus is sharp on the peacock, drawing the viewer's attention to its striking plumage and regal presence.
\end{minipage}
\par\vspace{0.6em}
\begin{minipage}[t]{0.322\linewidth}
\centering
\small\textbf{FLUX.2 Base}\par\vspace{0.35em}
\includegraphics[width=\linewidth]{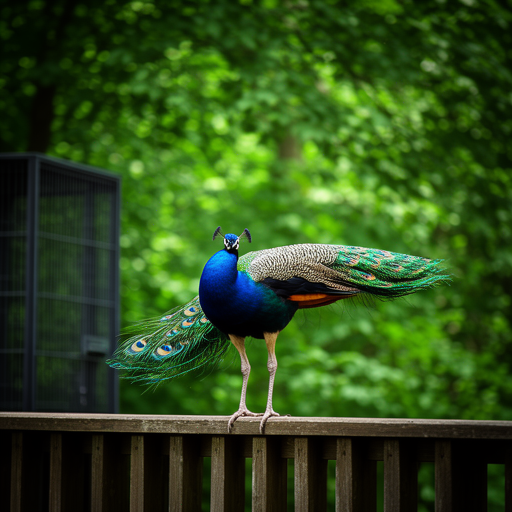}
\end{minipage}\hfill
\begin{minipage}[t]{0.322\linewidth}
\centering
\small\textbf{AlphaGRPO}\par\vspace{0.35em}
\includegraphics[width=\linewidth]{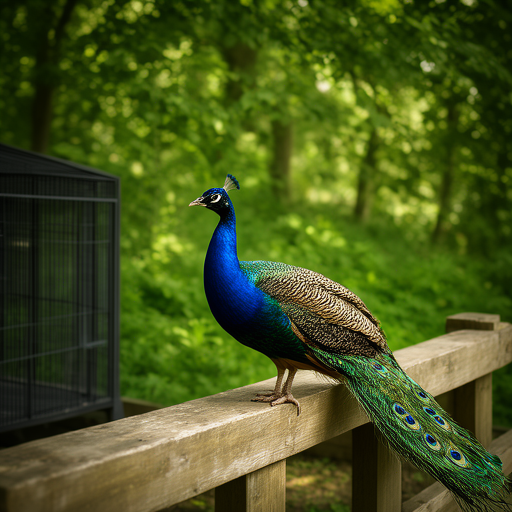}
\end{minipage}\hfill
\begin{minipage}[t]{0.322\linewidth}
\centering
\small\textbf{\modelname{}}\par\vspace{0.35em}
\includegraphics[width=\linewidth]{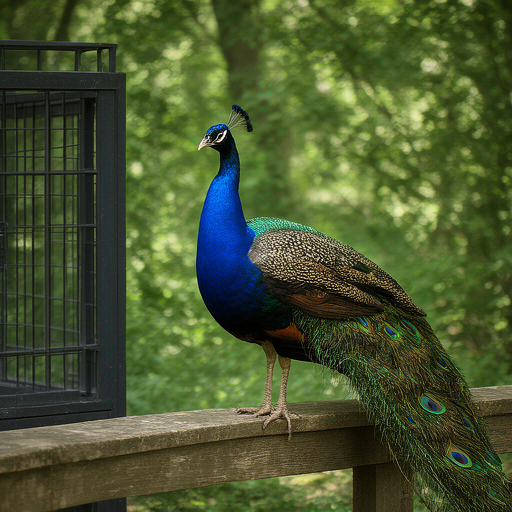}
\end{minipage}
\caption{Selected FLUX.2 comparison on HPSv3 (prompt 141).}
\label{fig:supp_hpsv3_official_141}
\end{figure}

\clearpage

\begin{figure}[!ht]
\centering
\begin{minipage}{\linewidth}
\small\textbf{Prompt.} Certainly, here's a detailed description of the image:

The image captures a serene beach scene bathed in soft, diffused light. The focal point consists of a row of white beach umbrellas with distinctive rounded tops, each sheltering lounge chairs on the sandy shore. A few individuals are seen relaxing in the chairs, some appearing to be sunbathing.

The beach stretches out into the distance, meeting the ocean with gentle waves lapping at the shore. People are scattered along the beach, some wading in the water, others strolling along the coastline. The sky is a pale, almost cloudless expanse, contributing to the overall sense of calm and tranquility.

In the foreground, lush greenery hints at the tropical location, framing the scene and adding a touch of vibrancy. The composition is balanced, with the beach umbrellas and chairs arranged in a way that leads the eye towards the ocean. The overall tone of the image is peaceful and inviting, conveying a sense of relaxation and escape.
\end{minipage}
\par\vspace{0.6em}
\begin{minipage}[t]{0.322\linewidth}
\centering
\small\textbf{FLUX.2 Base}\par\vspace{0.35em}
\includegraphics[width=\linewidth]{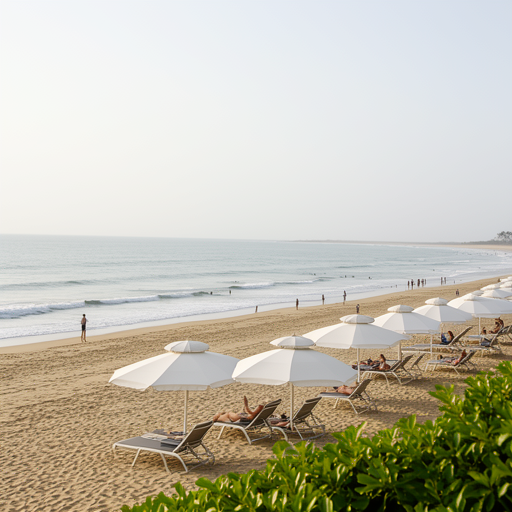}
\end{minipage}\hfill
\begin{minipage}[t]{0.322\linewidth}
\centering
\small\textbf{AlphaGRPO}\par\vspace{0.35em}
\includegraphics[width=\linewidth]{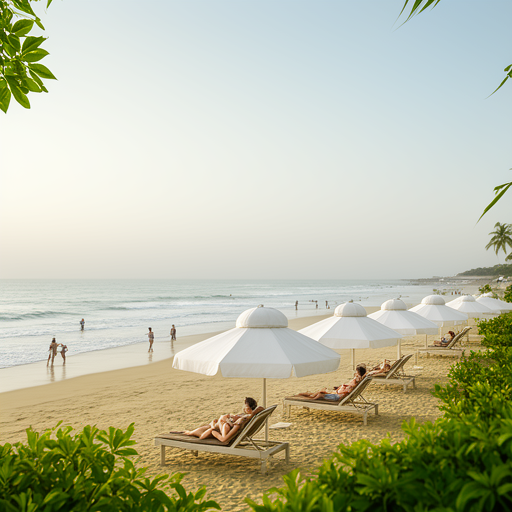}
\end{minipage}\hfill
\begin{minipage}[t]{0.322\linewidth}
\centering
\small\textbf{\modelname{}}\par\vspace{0.35em}
\includegraphics[width=\linewidth]{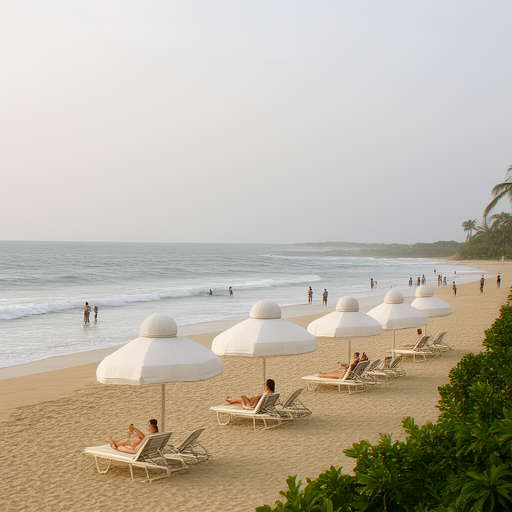}
\end{minipage}
\caption{Selected FLUX.2 comparison on HPSv3 (prompt 6303).}
\label{fig:supp_hpsv3_official_6303}
\end{figure}

\begin{figure}[!ht]
\centering
\begin{minipage}{\linewidth}
\small\textbf{Prompt.} Captain Hook standing at the bow of the Jolly Roger pirate ship at sunset, his golden hook gleaming, red coat billowing, Tinker Bell trapped in a lantern hanging from the mast, the silhouette of Peter Pan visible on a distant cloud, dramatic orange sky, Disney villain style
\end{minipage}
\par\vspace{0.6em}
\begin{minipage}[t]{0.322\linewidth}
\centering
\small\textbf{FLUX.2 Base}\par\vspace{0.35em}
\includegraphics[width=\linewidth]{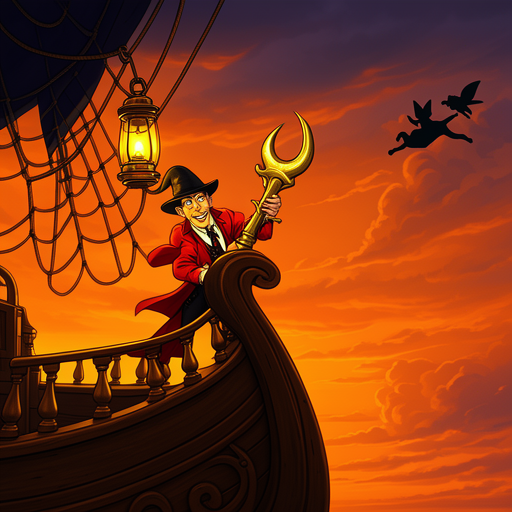}
\end{minipage}\hfill
\begin{minipage}[t]{0.322\linewidth}
\centering
\small\textbf{AlphaGRPO}\par\vspace{0.35em}
\includegraphics[width=\linewidth]{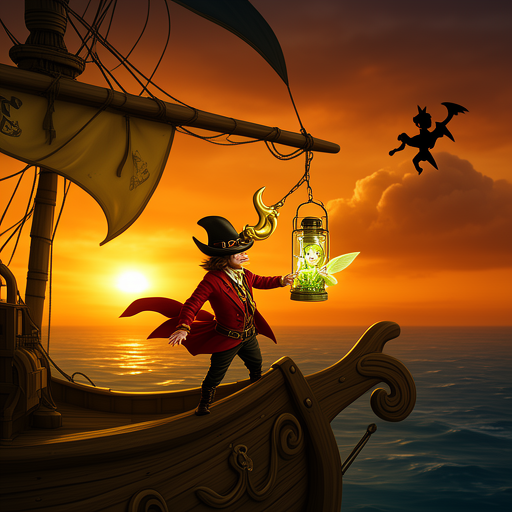}
\end{minipage}\hfill
\begin{minipage}[t]{0.322\linewidth}
\centering
\small\textbf{\modelname{}}\par\vspace{0.35em}
\includegraphics[width=\linewidth]{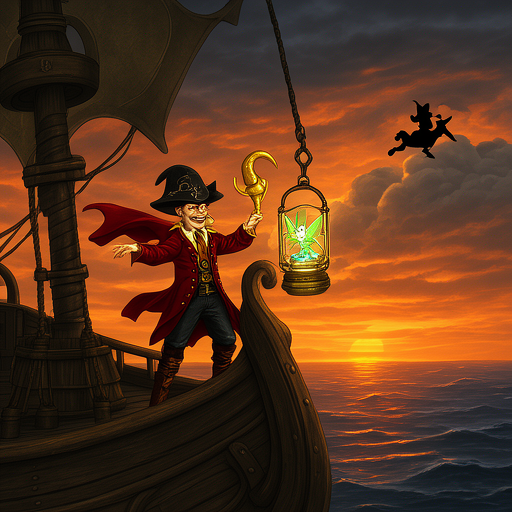}
\end{minipage}
\caption{Selected FLUX.2 comparison on WeGenBench-EN (prompt 56).}
\label{fig:supp_wegenbench_en_56}
\end{figure}

\clearpage

\begin{figure}[!ht]
\centering
\begin{minipage}{\linewidth}
\small\textbf{Prompt.} CG painting of Captain Jack Sparrow leaping from a crumbling dock onto a swinging rope, tattered maroon coat flapping, multiple rings glinting on his fingers, compass swinging from his belt, no crew members present, stormy green sea below, cinematic lighting, dramatic shadows, tense anticipation
\end{minipage}
\par\vspace{0.6em}
\begin{minipage}[t]{0.322\linewidth}
\centering
\small\textbf{FLUX.2 Base}\par\vspace{0.35em}
\includegraphics[width=\linewidth]{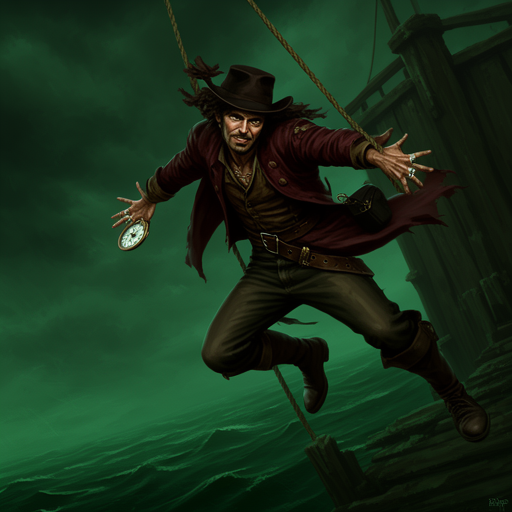}
\end{minipage}\hfill
\begin{minipage}[t]{0.322\linewidth}
\centering
\small\textbf{AlphaGRPO}\par\vspace{0.35em}
\includegraphics[width=\linewidth]{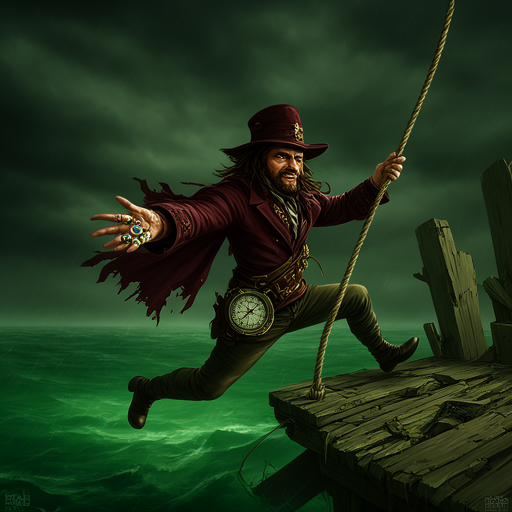}
\end{minipage}\hfill
\begin{minipage}[t]{0.322\linewidth}
\centering
\small\textbf{\modelname{}}\par\vspace{0.35em}
\includegraphics[width=\linewidth]{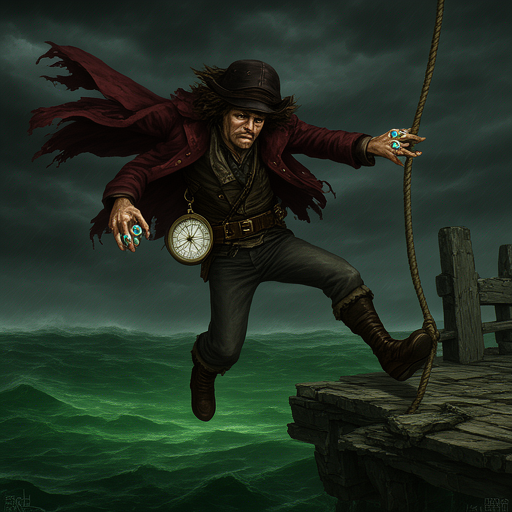}
\end{minipage}
\caption{Selected FLUX.2 comparison on WeGenBench-EN (prompt 68).}
\label{fig:supp_wegenbench_en_68}
\end{figure}

\begin{figure}[!ht]
\centering
\begin{minipage}{\linewidth}
\small\textbf{Prompt.} A balloon-animal sculpture of SpongeBob SquarePants made from shiny yellow and brown twisted balloons, rectangular shape carefully formed, no other objects in the frame, clean white background, soft diffused overhead lighting
\end{minipage}
\par\vspace{0.6em}
\begin{minipage}[t]{0.322\linewidth}
\centering
\small\textbf{FLUX.2 Base}\par\vspace{0.35em}
\includegraphics[width=\linewidth]{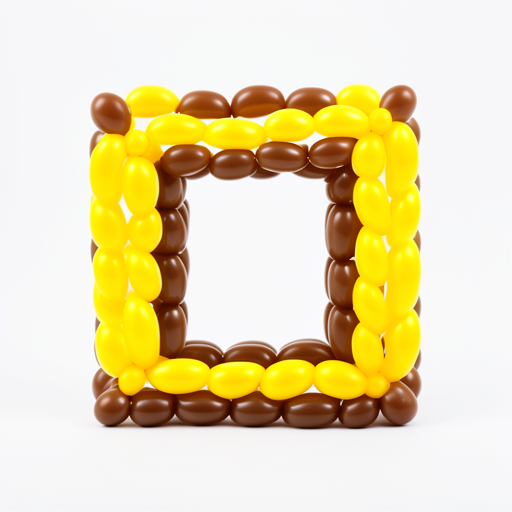}
\end{minipage}\hfill
\begin{minipage}[t]{0.322\linewidth}
\centering
\small\textbf{AlphaGRPO}\par\vspace{0.35em}
\includegraphics[width=\linewidth]{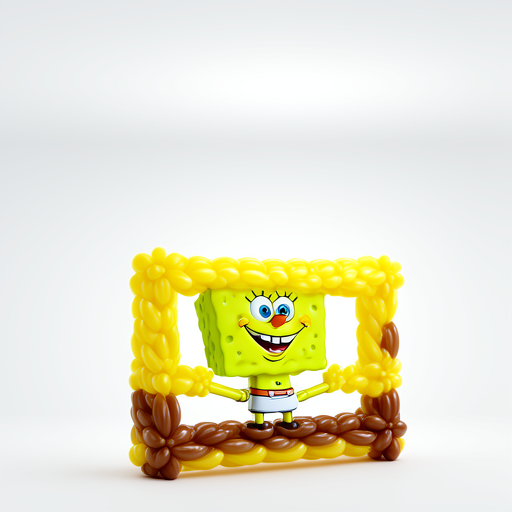}
\end{minipage}\hfill
\begin{minipage}[t]{0.322\linewidth}
\centering
\small\textbf{\modelname{}}\par\vspace{0.35em}
\includegraphics[width=\linewidth]{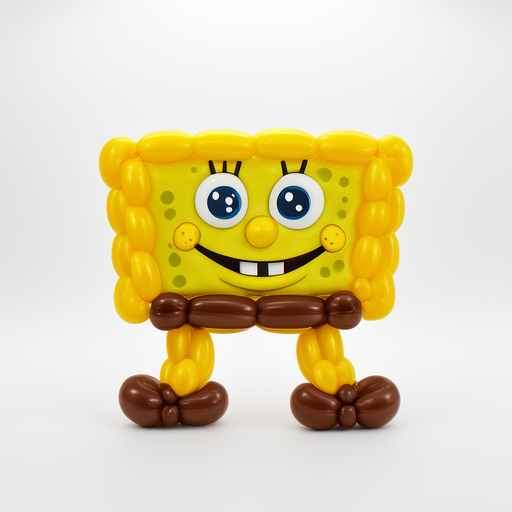}
\end{minipage}
\caption{Selected FLUX.2 comparison on WeGenBench-EN (prompt 103).}
\label{fig:supp_wegenbench_en_103}
\end{figure}

\clearpage

\begin{figure}[!ht]
\centering
\begin{minipage}{\linewidth}
\small\textbf{Prompt.} A tablet with its screen lit, propped against a cookbook, flour-dusted countertop in the foreground, a kitchen window with herbs on the sill behind
\end{minipage}
\par\vspace{0.6em}
\begin{minipage}[t]{0.322\linewidth}
\centering
\small\textbf{FLUX.2 Base}\par\vspace{0.35em}
\includegraphics[width=\linewidth]{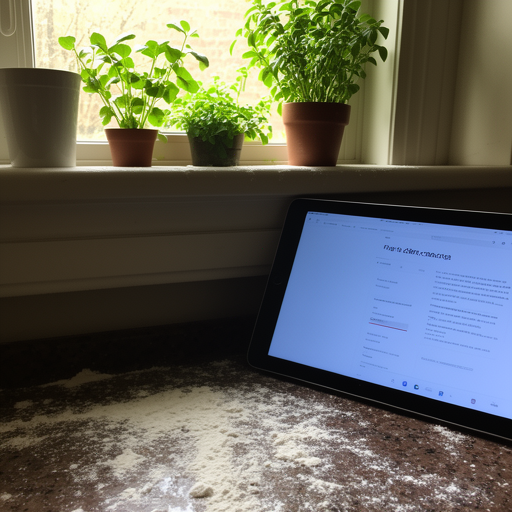}
\end{minipage}\hfill
\begin{minipage}[t]{0.322\linewidth}
\centering
\small\textbf{AlphaGRPO}\par\vspace{0.35em}
\includegraphics[width=\linewidth]{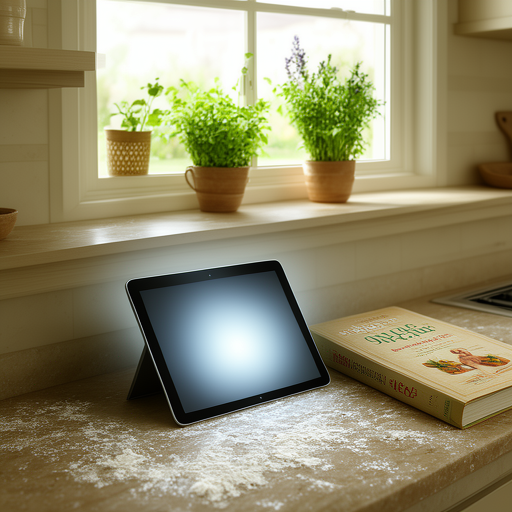}
\end{minipage}\hfill
\begin{minipage}[t]{0.322\linewidth}
\centering
\small\textbf{\modelname{}}\par\vspace{0.35em}
\includegraphics[width=\linewidth]{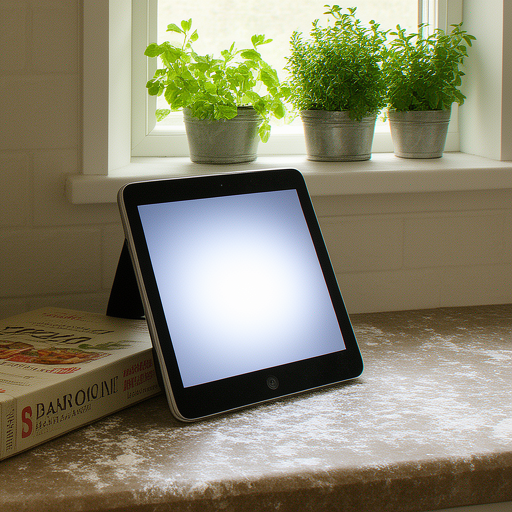}
\end{minipage}
\caption{Selected FLUX.2 comparison on WeGenBench-EN (prompt 813).}
\label{fig:supp_wegenbench_en_813}
\end{figure}

\begin{figure}[!ht]
\centering
\begin{minipage}{\linewidth}
\small\textbf{Prompt.} running greyhound, angular lines, overlapping transparent planes, motion blur, gray silver tones, Futurism, Balla style
\end{minipage}
\par\vspace{0.6em}
\begin{minipage}[t]{0.322\linewidth}
\centering
\small\textbf{FLUX.2 Base}\par\vspace{0.35em}
\includegraphics[width=\linewidth]{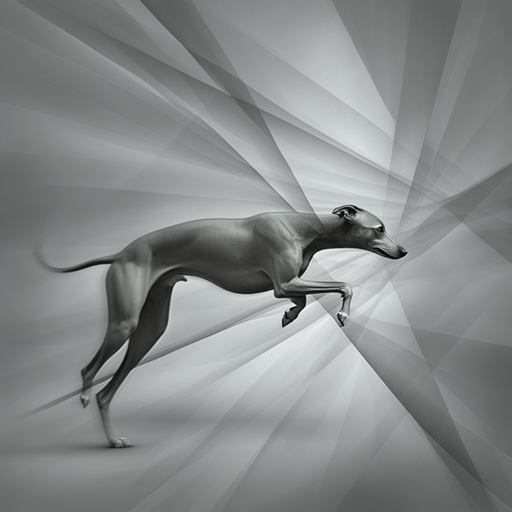}
\end{minipage}\hfill
\begin{minipage}[t]{0.322\linewidth}
\centering
\small\textbf{AlphaGRPO}\par\vspace{0.35em}
\includegraphics[width=\linewidth]{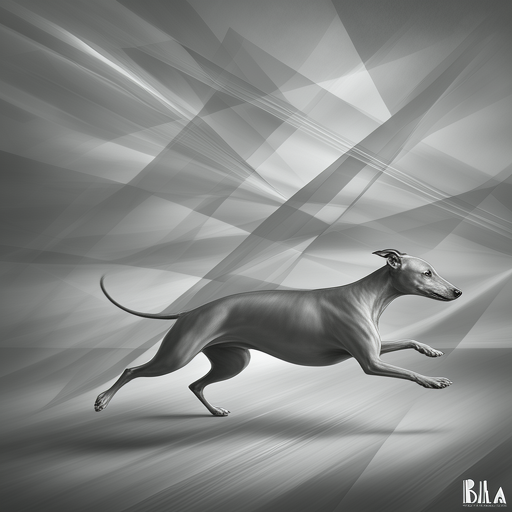}
\end{minipage}\hfill
\begin{minipage}[t]{0.322\linewidth}
\centering
\small\textbf{\modelname{}}\par\vspace{0.35em}
\includegraphics[width=\linewidth]{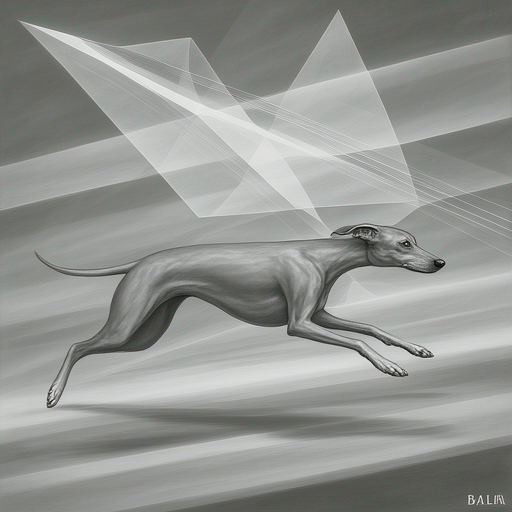}
\end{minipage}
\caption{Selected FLUX.2 comparison on WeGenBench-EN (prompt 893).}
\label{fig:supp_wegenbench_en_893}
\end{figure}

\clearpage

\end{document}